%% file: TC-GEM_arxiv.tex
\documentclass[letterpaper]{article} 
\usepackage[preprint]{aaai2027}  

\usepackage[hyphens]{url}  
\usepackage{graphicx}      
\usepackage{natbib}        
\usepackage{bibunits}
\usepackage{caption}       
\usepackage{amsmath}
\usepackage{amssymb}
\usepackage{booktabs}
\usepackage{multirow}

\title{TC-GEM: A Temperature--Concentration Conditioned Generative Model for Electrolyte Formulation Design}

\author{
    Boxuan Zhang\equalcontrib\textsuperscript{\rm 1,\rm 2},
    Shuwen Qi\equalcontrib\textsuperscript{\rm 1,\rm 3},
    Jiahui Shi\corresponding\textsuperscript{\rm 1,\rm 2},\\
    Zhan'ao Yao\textsuperscript{\rm 4,\rm 5},
    Yun-Pei Liu\textsuperscript{\rm 6},
    Haichao Huang\textsuperscript{\rm 7},\\
    Zilin Chen\textsuperscript{\rm 7},
    Linjing Li\textsuperscript{\rm 1,\rm 2},
    Daniel Dajun Zeng\textsuperscript{\rm 1,\rm 2}
}
\affiliations{
    \textsuperscript{\rm 1}State Key Laboratory of Multimodal Artificial Intelligence Systems,
    Institute of Automation, Chinese Academy of Sciences,
    Beijing, China\\
    \textsuperscript{\rm 2}School of Artificial Intelligence,
    University of Chinese Academy of Sciences, Beijing, China\\
    \textsuperscript{\rm 3}School of Advanced Interdisciplinary Sciences,
    University of Chinese Academy of Sciences, Beijing, China\\
    \textsuperscript{\rm 4}State Key Laboratory of High Performance Ceramics,
    Shanghai Institute of Ceramics, Chinese Academy of Sciences,
    Shanghai, China\\
    \textsuperscript{\rm 5}Center of Materials Science and Optoelectronics Engineering,
    University of Chinese Academy of Sciences, Beijing, China\\
    \textsuperscript{\rm 6}Shanghai Smart Logic Technology Co., Ltd., Shanghai, China\\
    \textsuperscript{\rm 7}Tsinghua Shenzhen International Graduate School,
    Tsinghua University, Shenzhen, China\\
    jiahui.shi@ia.ac.cn
}

\begin{document}

\maketitle

\begin{bibunit}[aaai2027]

\begin{abstract}
Electrolytes critically determine ionic transport, electrochemical performance,
and battery safety, making their rational design a key challenge for
next-generation batteries. Although recent AI approaches have enabled inverse
electrolyte design, existing liquid-electrolyte generators typically fix
temperature and salt concentration or generate them as part of the output,
rather than accepting them as continuous query conditions. This limits their
applicability when target properties must be satisfied at unseen combinations
within a continuous operating domain. To address this limitation, we present
TC-GEM, a Temperature--Concentration Conditioned Generative Electrolyte Model for
inverse electrolyte formulation design. Given a queried temperature and salt
concentration together with five target properties, TC-GEM generates
solvent--salt formulations tailored to the specified condition. TC-GEM combines
Flow Matching with a condition-modulated residual velocity network, mixed
timestep sampling, and endpoint property alignment. Experiments demonstrate
that TC-GEM consistently outperforms generative baselines, reducing
inverse-design error relative to the strongest baseline for each metric by
4.1--10.6\% under densely supported conditions and 19.3--26.6\% under held-out
temperature--concentration conditions. Molecular dynamics simulations further
show lower five-property target-matching errors than generative baselines,
cross-condition reuse, and library retrieval. These
results demonstrate that TC-GEM provides an accurate and extensible framework
for electrolyte design across diverse operating conditions.
\end{abstract}


\begin{links}
    \link{Code}{https://github.com/ScienceOne-AI/S1-Electrolyte}
\end{links}

\newpage

\section{Introduction}

Liquid electrolytes mediate ion transport between battery electrodes and strongly
influence interfacial stability, power capability, cycle life, and safety
\citep{xu2004nonaqueous,wang2022liquid}. Their design requires jointly selecting
salt and solvent identities and component ratios while balancing coupled
physicochemical and transport properties. Electrolyte behavior also varies
substantially with temperature and salt concentration, which affect ion mobility,
solvation, viscosity, diffusion, and conductivity
\citep{giffin2022concentration,deblasio2024calisol}. These dependencies make
formulation design condition-specific: target properties must be considered
together with the temperature and salt concentration at which they are required.

Identifying formulations under this joint property--condition specification is
challenging because the composition space is combinatorial and distinct mixtures
may satisfy the same targets. Existing inverse-design workflows address this
challenge through screening or optimization over predefined candidates using
experiments, simulations, or learned property models
\citep{korth2014virtual,qu2015electrolyte,sharma2023formulation,dave2022autonomous,zhu2024differentiable}.
Conditional generative models offer a direct one-to-many alternative by learning
to sample multiple formulations from target requirements. BAMBOO-MIXER uses
conditional diffusion for multicomponent electrolyte generation~\citep{yang2026bamboo}, while
ElectrolyteGPT adopts an autoregressive formulation representation for
property-guided generation~\citep{kim2026electrolytegpt}. However,
these methods either operate at fixed temperature--concentration settings or
generate temperature and concentration as part of the output, rather than
accepting them as externally specified continuous conditions. They therefore do
not directly support inverse design at arbitrary queried points throughout a
continuous temperature--concentration domain.

To address this gap, we present TC-GEM, a Temperature--Concentration Conditioned
Generative Electrolyte Model for inverse formulation design. Given five target
properties together with a queried temperature and salt concentration, TC-GEM
generates solvent--salt formulations tailored to the specified operating
condition. Built on Flow Matching \citep{lipman2023flow}, TC-GEM separately
encodes property targets and operating variables, integrates them through a
condition-modulated residual velocity network, and employs mixed timestep
sampling with endpoint property alignment. Together, these components enable
condition-specific formulation generation throughout a continuous operating
domain.

Our main contributions are:
\begin{itemize}
    \item We formulate electrolyte inverse design over a continuous
    temperature--concentration domain and evaluate it under densely supported
    conditions and across held-out temperature--concentration regions.

    \item We introduce TC-GEM, the first electrolyte generative model that jointly treats temperature and salt concentration as continuous external queries.
    Given five target properties, TC-GEM integrates separate property and operating-condition encoders with a condition-modulated Flow Matching generator to generate formulations tailored to specific operating conditions.

    \item We conduct extensive experiments covering both densely supported
    conditions and held-out temperature--concentration regions. TC-GEM achieves
    the highest inverse-design accuracy among the evaluated generators, reducing
    error relative to the strongest baseline for each metric by 4.1--10.6\% under
    densely supported conditions and by 19.3--26.6\% in held-out regions.
    Molecular dynamics simulations further provide physics-based validation of
    representative generated formulations.
\end{itemize}

\section{Related Work}

\subsection{Inverse Design of Electrolyte Formulations}

Electrolyte inverse design commonly screens or optimizes a predefined chemical
space. Early quantum-chemical and virtual high-throughput workflows screen
molecules by electrochemical stability and related properties
\citep{korth2014virtual,husch2015screening,cheng2015accelerating,qu2015electrolyte}.
More recent studies combine experiments, molecular simulations, and learned
formulation--property models to evaluate mixtures
\citep{sharma2023formulation,chew2025mixtures}.
GeoMix incorporates molecular geometry and intermolecular interactions for
conductivity prediction~\citep{li2025geomix}; Uni-ELF uses molecular- and
mixture-level pretraining for property prediction and formulation
design~\citep{zeng2024unielf}. Bayesian optimization,
autonomous laboratories, and differentiable objectives guide the selection of
solvents, salts, component ratios, and additives
\citep{hildenbrand2022bayesian,dave2022autonomous,zhu2024differentiable}.
In many such workflows, temperature and salt concentration are fixed by the
design campaign or supplied only to a forward property model; exploring a
different operating condition therefore requires repeating the search or
optimization process. These approaches efficiently identify promising
candidates, but do not learn a reusable one-to-many inverse distribution for
direct condition-specific sampling.

\subsection{Conditional Generative Models}

Conditional generative models learn design distributions under user-specified
attributes, providing a direct one-to-many alternative to search-based inverse
design. Representative model families include conditional variational
autoencoders, diffusion models, and Flow Matching
\citep{sohn2015cvae,ho2020ddpm,lipman2023flow}. Task-specific generators span
protein design with RFdiffusion~\citep{watson2023rfdiffusion}; molecular generation
with equivariant diffusion~\citep{hoogeboom2022edm}, GeoLDM~\citep{xu2023geoldm},
Graph DiT~\citep{liu2024graphdit}, and equivariant variational Flow
Matching~\citep{eijkelboom2025controlled}; and crystal generation with
CDVAE~\citep{xie2022cdvae}, MatterGen~\citep{zeni2025mattergen}, and
CrystalFlow~\citep{luo2025crystalflow}.
In liquid-electrolyte design, the closest generative studies are BAMBOO-MIXER and
ElectrolyteGPT. BAMBOO-MIXER uses conditional diffusion to generate
multicomponent formulations from target electrolyte properties, but performs
generation at fixed temperature and salt concentration~\citep{yang2026bamboo}. ElectrolyteGPT
introduces a formulation line notation and an autoregressive transformer that
generates formulation variables, including temperature and concentration, under
property requirements~\citep{kim2026electrolytegpt}. Neither accepts temperature and salt concentration as external continuous
queries; TC-GEM generates formulations tailored to these specified conditions.

\section{Method}

\begin{figure*}[t]
    \centering
    \includegraphics[width=\textwidth]{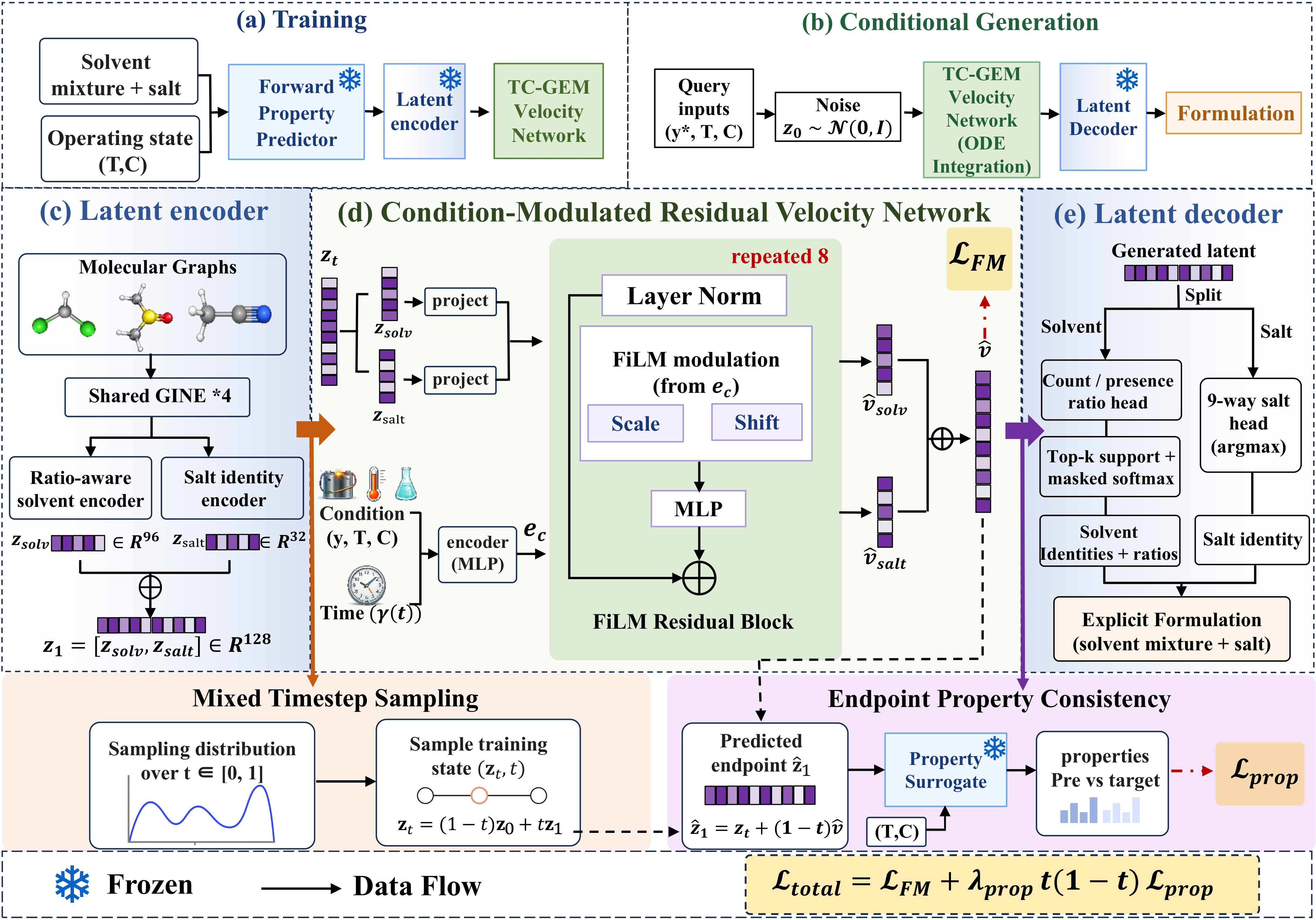}
    \caption{Overall framework of TC-GEM. (a) and (b) illustrate the training and
    conditional generation processes. (c--e) detail the latent encoder,
    Cond-ResMLP velocity network, and latent decoder, while the bottom panels
    show mixed timestep sampling and endpoint property consistency. Snowflakes
    denote frozen modules.}
    \label{fig:tc-gem-overview}
\end{figure*}

\subsection{Problem Formulation}

Let \(\mathcal{V}_{\mathrm{solv}}\) and \(\mathcal{V}_{\mathrm{salt}}\) denote
fixed solvent and lithium-salt vocabularies. A formulation is
\begin{equation}
f=(\mathcal{S}_{f},\mathbf{r}_{f},a_f),\qquad
\mathcal{S}_{f}\subseteq\mathcal{V}_{\mathrm{solv}},\quad
1\leq |\mathcal{S}_{f}|\leq 6,
\end{equation}
where \(\mathbf{r}_{f}\) contains nonnegative solvent mole fractions summing to
one and \(a_f\in\mathcal{V}_{\mathrm{salt}}\) is one salt identity. At
temperature \(T\) and salt molality \(C\), the response is
\begin{equation}
\mathbf{y}=(\rho,\epsilon,\eta,D,\kappa),
\end{equation}
representing density, dielectric constant, viscosity, diffusion coefficient,
and conductivity. We use molality, measured in
\(\mathrm{mol\,kg_{solvent}^{-1}}\), as the concentration coordinate; it is a
query variable rather than part of the solvent ratios.

Given \(\mathbf{y}^{\star}\) and queried \((T,C)\), we learn
\begin{equation}
p_{\theta}\!\left(f\mid\mathbf{y}^{\star},T,C\right)
\end{equation}
and draw multiple valid formulations. This distributional objective reflects
that distinct solvent--salt compositions can match the same response under one
operating condition.

\subsection{Formulation Representation and Pipeline}

Figure~\ref{fig:tc-gem-overview} summarizes the complete training and generation
pipeline.
Direct generation in the explicit formulation space must jointly choose a
variable-size solvent set, assign continuous fractions on the solvent simplex,
and select a categorical salt. We therefore learn a continuous composition latent
before training the conditional generator. Freezing this encoder--decoder
interface separates formulation reconstruction from conditional transport and
places every generative method on the same learned formulation manifold.

A frozen composition-only encoder maps each formulation to
\(\mathbf{z}_1=[\mathbf{z}_{\mathrm{solv}},\mathbf{z}_{\mathrm{salt}}]\in
\mathbb{R}^{96+32}\). A shared GINE~\citep{hu2020strategies} embeds vocabulary molecular graphs, followed
by a ratio-aware solvent-set branch that models interactions among unordered
components with attention \citep{lee2019settransformer}, and a salt-identity
branch. The frozen decoder
splits generated latents at the same boundary and reconstructs solvent support,
ratios, and salt identity. Encoder, decoder, and pretraining details are provided
in the Appendix under \emph{Formulation Representation Details}.

During training, fixed property labels are paired with encoded endpoints and
only the velocity network is updated. At inference, the query
\((\mathbf{y}^{\star},T,C)\) conditions ODE transport from
\(\mathbf{z}_0\sim\mathcal{N}(\mathbf{0},\mathbf{I})\) to a terminal latent that
the frozen decoder maps to \(\widehat f\). Repeated draws yield multiple
condition-specific formulations.

\subsection{TC-GEM}

\paragraph{Conditional Flow Matching.}
Flow Matching transports Gaussian noise through the formulation latent to sample
multiple candidates under each property--condition query. For each encoded formulation \(\mathbf{z}_1\), we sample
\(\mathbf{z}_0\sim\mathcal{N}(\mathbf{0},\mathbf{I})\) and use the linear path
\begin{equation}
\mathbf{z}_t=(1-t)\mathbf{z}_0+t\mathbf{z}_1,
\qquad
\mathbf{u}^{\star}_t=\mathbf{z}_1-\mathbf{z}_0.
\label{eq:linear-flow-path}
\end{equation}
Let \(\widetilde{\mathbf{c}}\) concatenate the normalized five properties,
temperature, and molality. The velocity network is trained with
\begin{equation}
\mathcal{L}_{\mathrm{FM}}
=\mathbb{E}\!\left[\ell_{\beta}\!\left(
 v_{\theta}(\mathbf{z}_t,t,\widetilde{\mathbf{c}}),
 \mathbf{u}^{\star}_t\right)\right],\qquad \beta=0.5,
\label{eq:fm-loss}
\end{equation}
where \(\ell_\beta\) is Smooth L1 averaged over 128 latent dimensions.

\paragraph{Condition-Modulated Residual Velocity Network.}
We implement the velocity field using a condition-modulated residual MLP,
denoted \textbf{Cond-ResMLP}. At each path location, the network must update
solvent-mixture and salt information jointly while adapting to both the target
properties and operating state. Separate input and output projections preserve
their distinct latent ranges, whereas a shared residual trunk permits repeated
condition-dependent coupling between them. The time--query context is injected
into every residual block through feature-wise linear modulation (FiLM)
\citep{perez2018film}, rather than relying on a single input fusion:
\begin{equation}
\begin{aligned}
\mathbf{h}_0&=\left[W^{\mathrm{in}}_{\mathrm{solv}}
\mathbf{z}^{\mathrm{solv}}_t,
W^{\mathrm{in}}_{\mathrm{salt}}\mathbf{z}^{\mathrm{salt}}_t\right],\\
\mathbf{e}_c&=\phi_c\!\left([\gamma(t),\widetilde{\mathbf{c}}]\right).
\end{aligned}
\label{eq:role-condition-projection}
\end{equation}
In each of the eight shared residual blocks, FiLM produces channel-wise scale
and shift parameters:
\begin{equation}
\begin{aligned}
(\boldsymbol{\alpha}_l,\boldsymbol{\delta}_l)&=g_l(\mathbf{e}_c),\\
\bar{\mathbf{h}}_l&=\operatorname{LN}(\mathbf{h}_l)
\odot(1+\boldsymbol{\alpha}_l)+\boldsymbol{\delta}_l,\\
\mathbf{h}_{l+1}&=\mathbf{h}_l+s_l\operatorname{MLP}_l(\bar{\mathbf{h}}_l),
\quad l=0,\ldots,7.
\end{aligned}
\label{eq:film-residual-block}
\end{equation}
Separate output heads map the shared state back to the 96- and 32-dimensional
velocity ranges. Layer widths and branch details are given in the Appendix.

\paragraph{Mixed Timestep Sampling.}
The continuous formulation latent jointly carries information originating from
discrete solvent support and salt identity together with continuous mixture ratios.
Around the path interior, neither noise nor formulation structure dominates, so the
velocity model must resolve both composition identity and ratio structure under the
query condition. To allocate more supervision to this transition region without
losing endpoint coverage, we sample from an equal mixture of uniform and
logit-normal timesteps:
\begin{equation}
\begin{aligned}
B&\sim\operatorname{Bernoulli}(1/2),\\
t&=(1-B)t_{\mathrm U}+B\,\operatorname{sigmoid}(\xi),\\
t_{\mathrm U}&\sim\mathcal{U}(0,1),\qquad
 \xi\sim\mathcal{N}(0,1).
\end{aligned}
\label{eq:mixed-timestep}
\end{equation}
The uniform component retains coverage of the complete path, while the
logit-normal component concentrates additional samples where noise and formulation
signal coexist.

\begin{table*}[t]
    \centering
    {\small
    \setlength{\tabcolsep}{2.2pt}
    \begin{tabular*}{\textwidth}{@{\extracolsep{\fill}}cccccc@{}}
        \toprule
        Benchmark & Method & Best@50 $\downarrow$ & Top-10@50 $\downarrow$ &
        Mean@50 $\downarrow$ & Latent reconstruction MAE $\downarrow$ \\
        \midrule
        \multirow[c]{4}{*}{\textit{Dense-ID}}
        & CVAE-TC & 0.0808 $\pm$ 0.0033 & 0.1459 $\pm$ 0.0060 & 0.3714 $\pm$ 0.0195 & 0.310 \\
        & DDPM-TC & \underline{0.0456 $\pm$ 0.0007} & \underline{0.0795 $\pm$ 0.0018} & \underline{0.1919 $\pm$ 0.0034} & \textbf{0.101} \\
        & FM-TC & 0.0480 $\pm$ 0.0012 & 0.0856 $\pm$ 0.0021 & 0.2091 $\pm$ 0.0049 & 0.146 \\
        & TC-GEM & \textbf{0.0438 $\pm$ 0.0005} & \textbf{0.0735 $\pm$ 0.0005} & \textbf{0.1715 $\pm$ 0.0016} & \underline{0.117} \\
        \midrule
        \multirow[c]{4}{*}{\textit{T/C-OOD}}
        & CVAE-TC & 0.0754 $\pm$ 0.0031 & 0.1477 $\pm$ 0.0049 & 0.3768 $\pm$ 0.0038 & 0.315 \\
        & DDPM-TC & \underline{0.0681 $\pm$ 0.0074} & \underline{0.1399 $\pm$ 0.0304} & 0.3845 $\pm$ 0.1446 & 1.640 \\
        & FM-TC & 0.0733 $\pm$ 0.0072 & 0.1421 $\pm$ 0.0129 & \underline{0.3329 $\pm$ 0.0325} & \underline{0.189} \\
        & TC-GEM & \textbf{0.0550 $\pm$ 0.0041} & \textbf{0.1035 $\pm$ 0.0065} & \textbf{0.2443 $\pm$ 0.0117} & \textbf{0.140} \\
        \bottomrule
    \end{tabular*}
    }
    \caption{Comparison of TC-GEM and baseline generators on Dense-ID and
    T/C-OOD. Latent reconstruction MAE measures decode--re-encode error in latent
    space. Bold and underlined entries indicate the best and second-best results
    within each benchmark.}
    \label{tab:main-results}
\end{table*}

\begin{figure*}[t]
    \centering
    \includegraphics[width=0.96\textwidth]{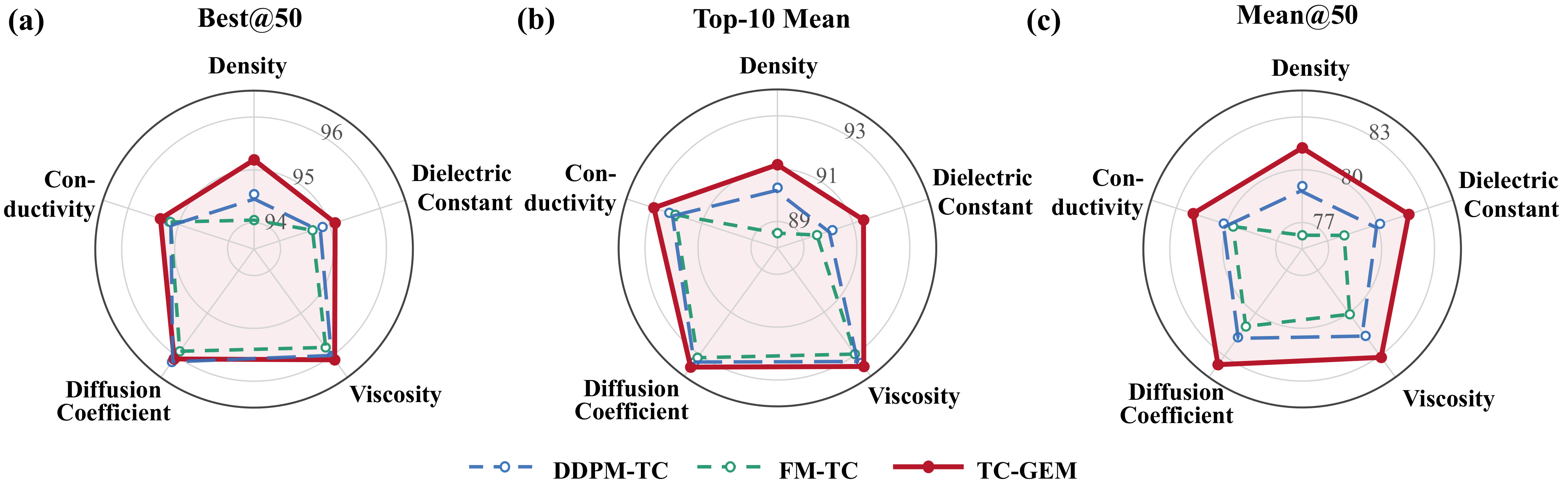}
    \caption{Property-wise Dense-ID performance of TC-GEM and baseline
    generators for (a) Best@50, (b) Top-10@50, and (c) Mean@50. The score is
    \(100(1-\text{normalized MAE})\), with higher values indicating better
    matching. CVAE-TC is omitted because its lower performance would reduce
    visual resolution.}
    \label{fig:dense-id-property-match-radar}
\end{figure*}

\paragraph{Endpoint Property Consistency Loss.}
Standard Flow Matching minimizes velocity error in latent coordinates, whereas the
inverse-design objective is agreement between the requested response and the
properties associated with the terminal formulation. Equal latent deviations need
not have equal effects on the five electrolyte properties. We therefore estimate
the endpoint and compare its predicted properties with the target:
\begin{equation}
\begin{aligned}
\widehat{\mathbf{z}}_1
&=\mathbf{z}_t+(1-t)v_{\theta}(\mathbf{z}_t,t,\widetilde{\mathbf{c}}),\\
\mathcal{L}_{\mathrm{prop}}
&=\ell_{\beta}\!\left(q_{\phi}(\widehat{\mathbf{z}}_1,T,C),
\widetilde{\mathbf{y}}\right).
\end{aligned}
\label{eq:property-consistency}
\end{equation}
where \(q_{\phi}\) is a separately parameterized, frozen latent property
surrogate. It is a four-block residual MLP of width 384 that maps the 128-dimensional
composition latent and normalized \((T,C)\) to five normalized properties; training
and validation details are provided in the Appendix under
\emph{Endpoint Property Surrogate}.

The complete objective is
\begin{equation}
\mathcal{L}_{\mathrm{total}}
=\mathcal{L}_{\mathrm{FM}}
+\lambda_{\mathrm{prop}}\,
\mathbb{E}\!\left[t(1-t)\mathcal{L}_{\mathrm{prop}}\right].
\label{eq:total-loss}
\end{equation}
The auxiliary term forms a training-time bridge from latent transport to the
requested response. Its weighting vanishes at the known endpoints and is largest
in the path interior. The surrogate shares no parameters with the benchmark
evaluator and,
like mixed timestep sampling, is removed at inference.


\section{Experiments}

\subsection{Data Construction}

We construct 70,000 formulation--condition records using a fixed, separately
trained forward predictor to label the five properties. The corpus spans
67 candidate solvents (66 observed in the corpus), nine lithium salts,
formulations containing one to six solvents,
\(T\in[-40,80]~{}^{\circ}\mathrm{C}\), and salt molality
\(C\in[0.10,1.00]~\mathrm{mol\,kg_{solvent}^{-1}}\). Joint experimental measurements of all five properties over this large
formulation--condition space are scarce and expensive to acquire.

The predictor is trained on 9,948 SL-EDB MD records~\citep{huang2026differentiable},
split 70/20/10 into training, validation, and test sets by solvent--salt system.
These data span $-65$--$80~{}^{\circ}\mathrm{C}$ and
$0.1$--$2.0~\mathrm{mol\,kg_{solvent}^{-1}}$, covering our benchmark T/C ranges.
It is frozen and shared by all methods for corpus labeling and evaluation.
Generation requires only its five-property interface, with no predictor calls
during ODE sampling or post-generation optimization. Held-out performance,
property transformations, and labeling details are given under
\emph{Forward Property Model} in the Appendix. MD independently
evaluates generated formulations after training.

\paragraph{Dense-ID.}
Dense In-Distribution Retrospective Design (Dense-ID) uses the full 70,000-record
corpus and 120 separately retained targets to evaluate recovery within densely
represented temperature and molality ranges.

\paragraph{T/C-OOD.}
Temperature--Concentration Core-to-Edge Extrapolation (T/C-OOD) uses 29,737
training records from the central region
\(T\in[-10,50]~{}^{\circ}\mathrm{C}\) and
\(C\in[0.25,0.85]~\mathrm{mol\,kg_{solvent}^{-1}}\). Its 120 test targets are
distributed equally among low-temperature, high-temperature, low-molality, and
high-molality regions, all within the range covered by the forward predictor.
The frozen endpoint property surrogate \(q_{\phi}\) is trained exclusively on
this center-region split, without access to held-out temperature--molality regions.

\paragraph{Regional T/C Grid.}
An independent \(7\times5\) temperature--molality grid covers the full domain with
30 targets per cell (1,050 total) for the regional analysis in
Figure~\ref{fig:tc-gem-regional-ood-heatmap}.

Complete sampling and split definitions are provided in the Appendix under \emph{Data Construction and Benchmark Splits}.

\subsection{Baselines}

We compare TC-GEM with three representative conditional generative families:
\textbf{CVAE-TC} \citep{sohn2015cvae}, \textbf{DDPM-TC}
\citep{ho2020ddpm}, and \textbf{FM-TC} \citep{lipman2023flow}. Existing
electrolyte generators do not provide the same
continuous interface over five target properties, temperature, and molality; we
therefore implement these three families using a common formulation
representation and experimental protocol. Every method receives the same seven
conditions and uses the same frozen encoder and decoder, training records,
target sets, property evaluator, and candidate budget. None of the methods uses
guidance or post-generation property optimization.

\subsection{Evaluation Metrics}

For target \(i\) and candidate \(n\), the five-property normalized error is
\begin{equation}
e_{i,n}=\frac{1}{5}\sum_{j=1}^{5}
\left|\widehat{y}_{i,n,j}^{\mathrm{norm}}-
 y_{i,j}^{\star,\mathrm{norm}}\right|.
\label{eq:evaluation-candidate-error}
\end{equation}
For each target, \textbf{Best@50} is the lowest error among 50 candidates,
\textbf{Top-10@50} averages the ten best candidates, and \textbf{Mean@50} averages
all 50. These values are averaged over targets; lower is better.

\noindent\textbf{Latent reconstruction MAE.} We decode each generated latent and
re-encode the formulation, reporting the latent MAE; lower values indicate
better reconstruction consistency.

\subsection{Implementation Details}

All methods are trained using the same fixed 90/10 train--validation split. Main
results are evaluated on 120 targets with 50 candidates per target and aggregated
over three training runs; error metrics are reported as the mean and sample
standard deviation across runs. Additional details on random seeds, optimization,
hardware, stopping criteria, and sampling are provided in the Appendix under \emph{Implementation Details}.

\begin{table*}[t]
    \centering
    {\small
    \setlength{\tabcolsep}{2.8pt}
    \begin{tabular*}{\textwidth}{@{\extracolsep{\fill}}clcccccc@{}}
        \toprule
        \multicolumn{1}{c}{Model} & \multicolumn{1}{c}{Variant} &
        \multicolumn{3}{c}{Dense-ID} & \multicolumn{3}{c}{T/C-OOD} \\
        \cmidrule(lr){3-5}\cmidrule(lr){6-8}
        & & Best@50 & Top-10@50 & Mean@50 & Best@50 & Top-10@50 & Mean@50 \\
        \midrule
        \multirow{4}{*}{TC-GEM}
        & Full
        & 0.0438 & \textbf{0.0735} & \textbf{0.1715}
        & \textbf{0.0550} & \textbf{0.1035} & \textbf{0.2443} \\
        & w/o Cond-ResMLP
        & 0.0462 & 0.0818 & 0.1989
        & 0.0699 & 0.1347 & 0.3216 \\
        & w/o Mixed Timestep Sampling
        & 0.0437 & 0.0760 & 0.1813
        & 0.0607 & 0.1150 & 0.2726 \\
        & w/o Endpoint Property Consistency Loss
        & \textbf{0.0428} & 0.0737 & 0.1732
        & 0.0557 & 0.1041 & 0.2444 \\
        \bottomrule
    \end{tabular*}
    }
    \caption{Ablation of Cond-ResMLP, Mixed Timestep Sampling, and Endpoint
    Property Consistency Loss on Dense-ID and T/C-OOD. Values are means over
    three training seeds. Lower values are better,
    and bold indicates the best result for each metric.}
    \label{tab:tc-gem-backbone-module-ablation}
\end{table*}

\begin{figure}[!t]
    \centering
    \includegraphics[width=0.97\columnwidth]{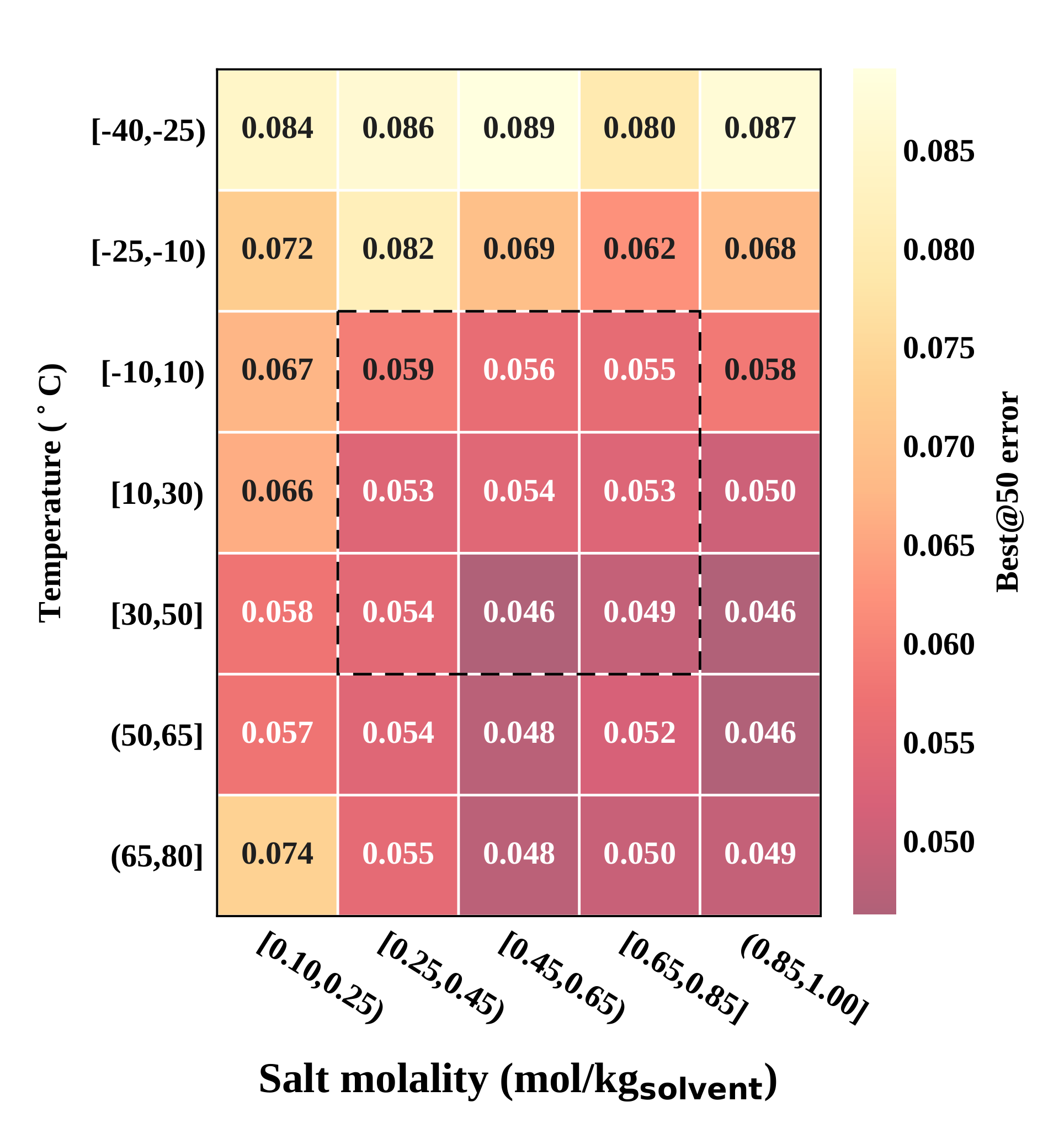}
    \caption{Best@50 error of TC-GEM across the temperature--molality grid. Cell
    annotations report the mean over three training seeds; lower values indicate
    better matching, and the dashed black box marks the center-region training
    support.}
    \label{fig:tc-gem-regional-ood-heatmap}
\end{figure}

\begin{figure*}[!t]
    \centering
    \includegraphics[width=0.90\textwidth]{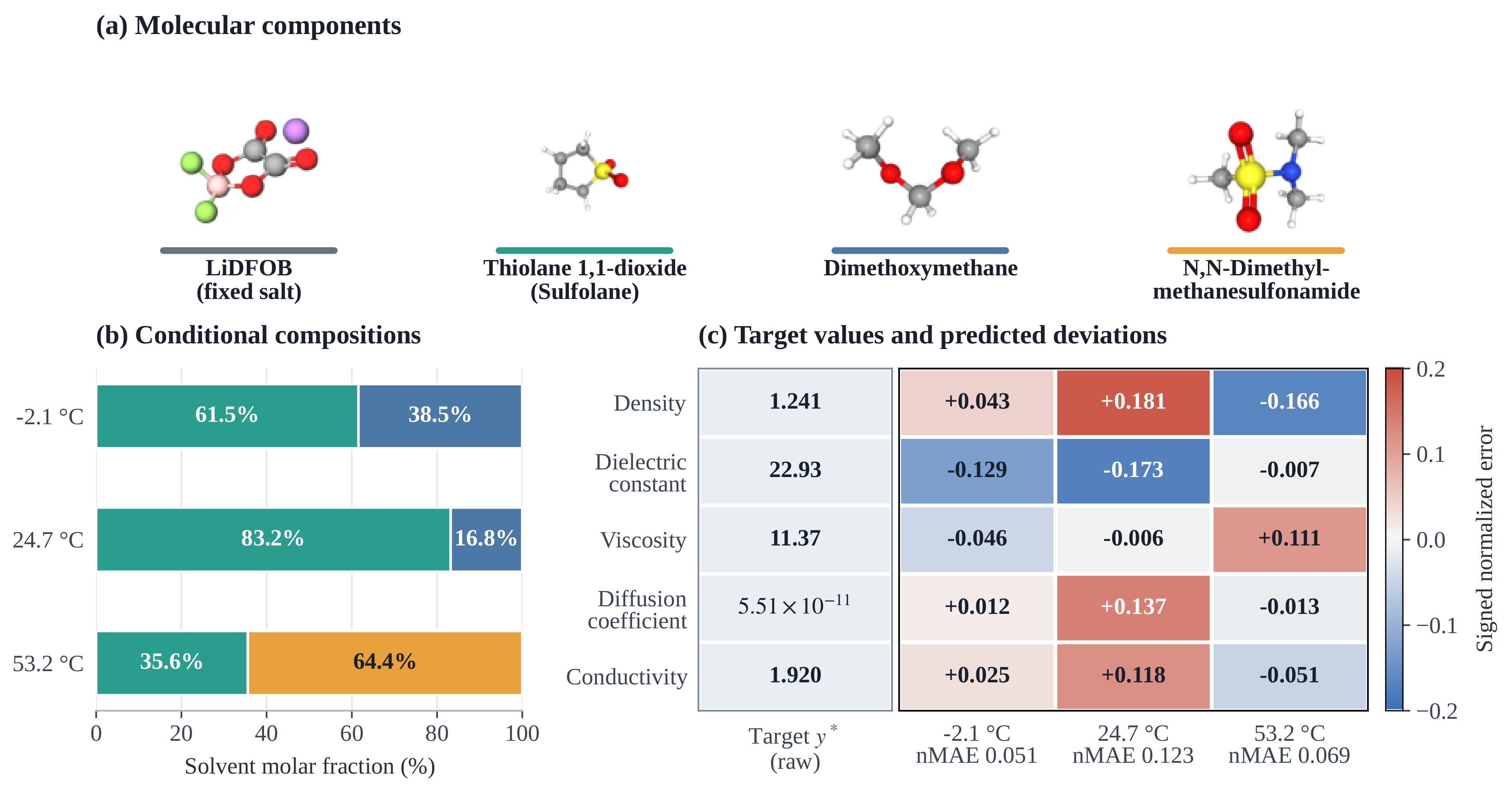}
    \caption{Condition-dependent formulations for target profile B with fixed
    LiDFOB and molality: (a) molecular components, (b) solvent fractions, and
    (c) target values and signed normalized errors at three temperatures.}
    \label{fig:tc-gem-conditional-formula-case-study}
\end{figure*}

\begin{figure}[!t]
    \centering
    \includegraphics[width=\columnwidth]{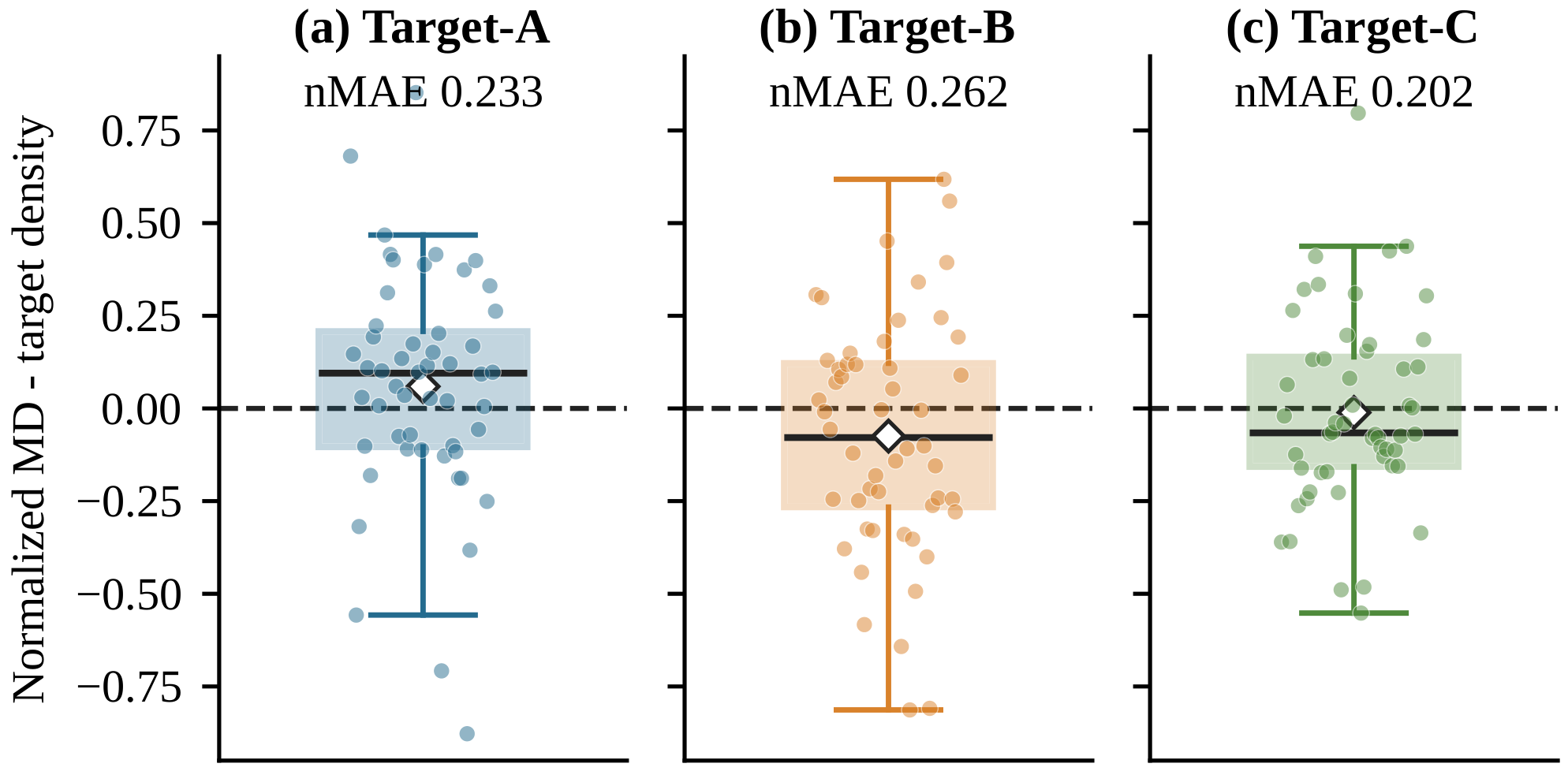}
    \caption{Normalized MD density residuals for Targets A--C in the initial
    validation set (52 TC-GEM formulations each). Black lines and white diamonds denote medians and
    means, and annotations report nMAE.}
    \label{fig:tc-gem-md-density-distributions}
\end{figure}

\input{tables/md_six_methods}

\subsection{Dense In-Distribution Performance}

TC-GEM achieves the best aggregate Dense-ID performance in
Table~\ref{tab:main-results}. Relative to DDPM-TC, the strongest baseline
on all three error metrics, it reduces Best@50, Top-10@50, and Mean@50 by 4.1\%,
7.6\%, and 10.6\%.

Figure~\ref{fig:dense-id-property-match-radar} shows that the single best
candidate is property dependent: TC-GEM leads density, dielectric constant, and
viscosity, while DDPM-TC and FM-TC remain slightly better for
diffusion coefficient and conductivity. For Top-10@50 and Mean@50, however,
TC-GEM leads all five properties. The gain therefore extends across the full
property vector when more than one proposal is considered.

\subsection{Generalization to Held-Out T/C Regions}

The separation widens under T/C-OOD. Against the strongest baseline for each
metric, TC-GEM reduces Best@50, Top-10@50, and Mean@50 by 19.3\%, 26.0\%, and
26.6\%. It also retains 100\% decoded validity,
\(96.08\%\pm0.58\%\) global uniqueness, and coverage of all 66 observed
solvents and nine salts. TC-GEM has the lowest latent reconstruction MAE at
0.140, whereas DDPM-TC reaches 1.640 under T/C-OOD.

Figure~\ref{fig:tc-gem-regional-ood-heatmap} localizes this behavior. Mean
Best@50 error increases from \(0.0534\pm0.0019\) in the training core to
\(0.0623\pm0.0036\) at single-axis edges and \(0.0673\pm0.0027\) at two-axis
corners. The coldest bins are consistently hardest, whereas several held-out
high-temperature cells remain close to core performance, showing that T/C
extrapolation difficulty is anisotropic rather than determined only by distance
from the training region.

At normalized MAE $\leq 0.10$, TC-GEM yields 12.55/5.92 distinct formulations
per query on Dense-ID/T/C-OOD, more than the three generic baselines.
Across all valid candidates, 58.13\%/56.69\% use solvent-support/salt combinations
absent from training; complete quality--diversity and novelty tables are in the appendix.

\subsection{Ablation Studies}

Table~\ref{tab:tc-gem-backbone-module-ablation} compares Full with a matched
Transformer core (6.56M versus 6.79M parameters) and separate removals of each
training module. All variants share the evaluation
protocol; standard deviations and paired differences are provided in the appendix.

Replacing the Transformer core with Cond-ResMLP reduces all six reported
errors by 5.35\%--13.80\% on Dense-ID and 21.39\%--24.05\% on T/C-OOD.

Removing Mixed Timestep Sampling worsens Top-10@50 and Mean@50 on both
benchmarks and Best@50 on T/C-OOD; Dense-ID Best@50 is nearly unchanged.
The Endpoint Property Consistency Loss has a smaller, metric-dependent effect:
removing it slightly improves Dense-ID Best@50 (0.0438 to 0.0428) but worsens
the other five errors; T/C-OOD Mean@50 changes only from 0.2443 to 0.2444.
Mixed Timestep Sampling is therefore the dominant training contribution, while
the consistency loss complements proposal-set quality rather than improving
every metric.

\subsection{Condition-Dependent Formulation Case Study}

Figure~\ref{fig:tc-gem-conditional-formula-case-study} fixes target profile B,
LiDFOB, and molality at \(0.632~\mathrm{mol\,kg_{solvent}^{-1}}\). At
\(-2.1~{}^{\circ}\mathrm{C}\) and \(24.7~{}^{\circ}\mathrm{C}\), the selected
formulations combine sulfolane with dimethoxymethane at 61.5/38.5 and 83.2/16.8
mole-percent ratios. At \(53.2~{}^{\circ}\mathrm{C}\), the co-solvent changes
to N,N-dimethylmethanesulfonamide, with a 35.6/64.4 mixture. The corresponding
five-property normalized MAEs are 0.051, 0.123, and 0.069, illustrating that the
same set of property targets can correspond to multiple distinct electrolyte
formulation systems under different operating conditions.

\subsection{Molecular Dynamics Validation}

The initial MD study evaluates 156 TC-GEM formulations:
four candidates for each of three five-property targets at 13
temperature--molality queries. Figure~\ref{fig:tc-gem-md-density-distributions}
shows their density residuals. The overall five-property normalized MAE is 0.285;
property-wise distributions appear in the Appendix.

Table~\ref{tab:md-six-methods} compares TC-GEM with three generative baselines,
cross-condition reuse, and training-library retrieval. Generators use the
predictor-selected Top-1 formulation from 100 proposals per query. TC-GEM's
mean normalized errors are 0.1747 (Dense-ID) and 0.2120 (T/C-OOD), lower than
all three generative baselines, reuse, and retrieval in both settings.


\section{Discussion}

The present study has two main limitations. Each formulation contains a single
lithium salt, and TC-GEM is trained on synthetic data; these choices limit the
chemical scope of the current study and may not capture the full variability of
experimentally measured electrolyte behavior. Future work will expand to multi-salt formulations with
broader multi-solvent and additive spaces, incorporate more experimentally
measured data into training, and evaluate generated candidates through wet-lab
synthesis and electrochemical testing. Connecting model generation and
simulation with experimental feedback could ultimately enable a closed-loop
computational--experimental workflow for electrolyte design.

\section{Conclusion}

In this work, we study a practically relevant setting in electrolyte inverse
design: generating formulations for desired properties at queried points within
a continuous temperature--concentration domain. We introduce TC-GEM, to our
knowledge the first electrolyte generative model to treat temperature and salt
concentration as jointly specified continuous external queries. TC-GEM
separately encodes property targets and operating variables in a
condition-modulated Flow Matching framework, augmented by mixed timestep
sampling and endpoint property alignment. Experiments show consistent
improvements over generative baselines under both densely supported and
held-out conditions, with larger gains in the latter. Molecular dynamics
simulations further validate the generated formulations in a physics-based
setting. These results establish TC-GEM
as an accurate and extensible framework for electrolyte design across
continuous operating conditions.


\clearpage
\FloatBarrier
\section*{Acknowledgments}
This work is financially supported in part by the Strategic Priority Research
Program of the Chinese Academy of Sciences under Grant XDA0680301, the National
Natural Science Foundation of China under Grants 72688101 and 72293575, as well
as the Young Scientists Fund of the State Key Laboratory of Multimodal Artificial
Intelligence Systems under Grant E6S9020703.

\FloatBarrier
\putbib[aaai2027]
\end{bibunit}

\clearpage
\appendix
\section*{Appendix}
\setcounter{secnumdepth}{2}
\setcounter{table}{0}
\setcounter{figure}{0}
\setcounter{equation}{0}
\renewcommand{\thetable}{A\arabic{table}}
\renewcommand{\thefigure}{A\arabic{figure}}
\renewcommand{\theequation}{A\arabic{equation}}

\begin{bibunit}[aaai2027]

\section{Formulation Representation Details}

\subsection{Explicit Formulation Interface}
The formulation interface is composition-only. Its explicit input contains 67
solvent mole-fraction positions and a categorical lithium-salt identity over the
nine salts admitted by the benchmark, yielding a 76-dimensional representation.
Each formulation contains one to six solvents with nonnegative fractions that
sum to one and one lithium salt. Temperature, salt molality, and target
properties do not enter the composition encoder; they are supplied only to the
conditional generator. The solvent portion therefore retains 67 fixed vocabulary
slots, while the 70,000-record constructed corpus contains 66 of these solvent
identities. The unused slot is the ionic-liquid entry
bis(trifluoromethylsulfonyl)azanide; 1-butyl-1-methylpyrrolidin-1-ium, which has
no occurrence in the constructed corpus and is not counted among the 66 observed
corpus solvents.

\subsection{Latent Encoder and Decoder}
A shared four-layer residual GINE maps each vocabulary molecular graph to a
256-dimensional embedding. Separate projections form the solvent and salt
branches. The solvent branch uses two layers of four-head ratio-aware set
attention with a 512-dimensional feed-forward width, while the salt branch
selects the code associated with the salt identity. Branchwise standardization
uses statistics fitted on the representation-training partition. Their outputs
are concatenated as
\begin{equation}
\begin{aligned}
\mathbf{z}_1=E_{\psi}(f)
&=\left[\mathbf{z}_{\mathrm{solv}},\mathbf{z}_{\mathrm{salt}}\right]
\in\mathbb{R}^{128},\\
\mathbf{z}_{\mathrm{solv}}&\in\mathbb{R}^{96},\qquad
\mathbf{z}_{\mathrm{salt}}\in\mathbb{R}^{32}.
\end{aligned}
\end{equation}
This boundary assigns roles to two latent ranges; individual coordinates may
still encode distributed composition information.

The frozen decoder splits each latent at the same 96/32 boundary. Its solvent
branch uses width 512, four residual blocks with width 1,024, and separate count,
support, and ratio heads. The predicted count sets
$k\in\{1,\ldots,6\}$, the top-$k$ support logits select solvent identities, and
a masked softmax normalizes their ratios. The salt branch uses width 256 and two
residual blocks with width 512, followed by the final model's native 9-way
Li-only head and argmax selection. The resulting solvent support, normalized
fractions, and salt identity are evaluated directly in the fixed 76-dimensional
formulation schema.

The nine salt classes are ordered as lithium hexafluorophosphate; lithium
bis(oxalato)borate; lithium bis(trifluoromethylsulfonyl)azanide; lithium
tetrafluoroborate; lithium perchlorate; lithium bis(fluorosulfonyl)azanide;
lithium difluoro(oxalato)borate; lithium trifluoromethanesulfonate; and lithium
bis(pentafluoroethylsulfonyl)azanide. This order is used by the decoder's native
9-way Li-only output path.

The encoder is pretrained with a temporary reconstruction head for solvent
support, ratios, count, and salt identity together with a codebook-conditioning
term. The temporary head is then discarded, branchwise latent statistics are
frozen, and the decoder is trained against frozen encoder latents with
composition reconstruction and decode--re-encode cycle objectives. All four
generators use these same frozen representation modules.

\subsection{Held-Out Representation Quality}
Table~\ref{app:tab:representation-quality} reports evaluation on the clean held-out
representation split. Ratio MAE is computed only over the nonzero solvent entries
in each reference formulation; here, ``reference'' denotes the held-out target
composition rather than an additional source of experimental measurements.
Support mistakes are measured separately by exact match, precision, recall, and
F1. Structural validity requires one to six selected solvents, nonnegative
normalized solvent fractions, and one of the nine benchmark lithium salts.

\begin{table*}[!t]
\centering
\small
\setlength{\tabcolsep}{3.2pt}
\begin{tabular}{lrrrrrrrrrr}
\toprule
Split & $N$ & Count & Exact & Prec. & Rec. & F1 & Ratio & Salt & Valid & Cycle \\
\midrule
Held-out, clean & 4,749 & 0.9716 & 0.9547 & 0.9908 & 0.9885 & 0.9897 & 0.00584 & 1.0000 & 1.0000 & 0.01480 \\
\bottomrule
\end{tabular}
\caption{This table reports held-out encoder--decoder quality. Cycle MAE compares each decoded
latent with its re-encoded latent; all other metrics are evaluated in explicit
formulation space. Count, exact, ratio, and salt denote count accuracy, exact
support match, ratio MAE, and salt accuracy, respectively.}
\label{app:tab:representation-quality}
\end{table*}

Support exact match is 1.000, 0.994, 0.966, 0.925, 0.848, and 0.851 for
one- through six-solvent formulations, respectively, over group sizes 54,
2,599, 650, 522, 462, and 462. The corresponding ratio MAEs on reference support are
0.0000, 0.00225, 0.00878, 0.01104, 0.01127, and 0.01133. Reconstruction is thus
strongest for the dominant unary and binary cases and degrades for the more
combinatorial five- and six-solvent supports. Overall, the 0.9547 exact-support
rate, 0.9897 support F1, 0.00584 ratio MAE, perfect salt accuracy and structural
validity, and 0.01480 cycle MAE establish the encoder--decoder as a high-quality,
reliable frozen formulation interface for the generator comparisons. It is not a
perfect autoencoder, with its principal reconstruction limitation concentrated in
five- and six-solvent support selection.

\section{TC-GEM Architecture and Training Objective}

\subsection{Condition and Time Processing}
TC-GEM receives five normalized property targets, normalized temperature, and
molality as a seven-dimensional query. It uses a 128-dimensional sinusoidal time
embedding and a 192-dimensional condition hidden layer. The solvent and salt
latents are projected separately to 288 and 96 dimensions and concatenated into
the 384-dimensional hidden state used by the velocity network.

\subsection{Condition-Modulated Residual Velocity Network}
Eight residual MLP blocks with expansion factor two, dropout 0.05, and residual
scale initialized to 0.1 couple the two latent ranges. In block $l$, the
query--time context produces feature-wise scale and shift parameters:
\begin{equation}
\begin{aligned}
(\boldsymbol{\alpha}_l,\boldsymbol{\delta}_l)&=g_l(\mathbf e_c),\\
\bar{\mathbf h}_l&=\operatorname{LN}(\mathbf h_l)
\odot(1+\boldsymbol{\alpha}_l)+\boldsymbol{\delta}_l,\\
\mathbf h_{l+1}&=\mathbf h_l+s_l\operatorname{MLP}_l(\bar{\mathbf h}_l).
\end{aligned}
\end{equation}
Separate output heads map the shared state back to the 96- and 32-dimensional
velocity ranges.

\subsection{Mixed Timestep and Endpoint Property Losses}
For $\mathbf z_0\sim\mathcal N(\mathbf0,\mathbf I)$, the linear path and target
velocity are
\begin{equation}
\mathbf z_t=(1-t)\mathbf z_0+t\mathbf z_1,
\qquad \mathbf u_t^\star=\mathbf z_1-\mathbf z_0.
\end{equation}
Training draws $t$ from an equal mixture of $\mathcal U(0,1)$ and a
logit-normal distribution obtained by applying the sigmoid to
$\mathcal N(0,1)$. The flow loss is Smooth L1 with $\beta=0.5$, averaged over
the 128 latent dimensions. A frozen surrogate $q_\phi$ evaluates the one-step
endpoint estimate
\(
\widehat{\mathbf z}_1=\mathbf z_t+(1-t)v_\theta(\mathbf z_t,t,\widetilde{\mathbf c})
\), giving
\begin{equation}
\mathcal L_{\mathrm{total}}=\mathcal L_{\mathrm{FM}}+
\lambda_{\mathrm{prop}}\,
\mathbb E\!\left[t(1-t)\mathcal L_{\mathrm{prop}}\right].
\end{equation}
Consistent with the main-text notation, the constant factor 4 used in the
implementation's $4t(1-t)$ weight is absorbed into $\lambda_{\mathrm{prop}}$
here. The full-corpus Dense-ID model uses $\lambda_{\mathrm{prop}}=0.0904289$,
whereas the center-only T/C-OOD model uses
$\lambda_{\mathrm{prop}}=0.0816125$. Equivalently, their implementation
multipliers are 0.0226072 and 0.0204031, respectively, when applied to
$4t(1-t)$. Both calibrations target an auxiliary-to-main
gradient ratio of approximately 5\% at the output head. The surrogate and
auxiliary loss are used only during training. Condition dropout is 0.02; no
classifier-free guidance is applied at inference.

\subsection{Parameter Accounting}
The trainable TC-GEM generator is the 6,792,328-parameter velocity network
itemized in Table~\ref{app:tab:parameter-counts}. The 2,419,973-parameter endpoint
surrogate participates in generator training but remains frozen and is therefore
reported separately rather than included in that total. The shared frozen
encoder, decoder, and benchmark evaluator are likewise outside the trainable
TC-GEM parameter count.

\begin{table}[!ht]
\centering
\small
\begin{tabular}{lr}
\toprule
TC-GEM component & Parameters \\
\midrule
Solvent input projection & 27,936 \\
Salt input projection & 3,168 \\
Condition encoder & 200,064 \\
Eight residual blocks & 6,511,112 \\
Output normalization & 768 \\
Solvent output head & 36,960 \\
Salt output head & 12,320 \\
\midrule
Total velocity network & 6,792,328 \\
Frozen endpoint surrogate & 2,419,973 \\
\bottomrule
\end{tabular}
\caption{This table gives the component-wise parameter counts. The endpoint surrogate, encoder,
decoder, and benchmark evaluator are frozen and excluded from the TC-GEM
trainable total.}
\label{app:tab:parameter-counts}
\end{table}

\section{Baseline Architectures and Fairness Controls}

\subsection{Baseline Specifications}
\paragraph{cVAE-TC.}
The conditional VAE operates on the whole 128-dimensional composition latent
and the same seven-dimensional query. Both conditional prior and posterior use
a 64-dimensional stochastic code; the encoder and decoder have width 384,
depth two, and dropout 0.05. Generation samples only from the conditional prior.
Training combines Smooth L1 reconstruction ($\beta=0.5$) with a KL term of
weight 0.01, warmed up over the first 30\% of at most 400 epochs.

\paragraph{DDPM-TC.}
The diffusion baseline uses a one-dimensional U-Net with base width 64,
multipliers $(1,2,4,8)$, four attention heads, and concatenated seven-variable
conditioning. It uses a cosine schedule with 1,000 timesteps, no self
conditioning, and no learned variance. Its parameter count is
16,854,657 and generation uses 1,000 denoising evaluations per candidate.

\paragraph{FM-TC.}
The flow-matching baseline treats the whole 128-dimensional latent as one token.
Its conditional Transformer has width 256, depth eight, eight attention heads,
a 1,024-dimensional MLP, dropout 0.05, and a 128-dimensional time embedding.
It uses the same Smooth L1 flow objective and a 100-step Heun solver, or 200
function evaluations per candidate. Its parameter count is
6,555,008.

\subsection{Matched Experimental Interface}
All four methods receive the same five properties and $(T,C)$ query and use the
same frozen encoder, decoder, training records, target lists, evaluator,
candidate budget, and generation seed. None uses guidance or post-generation
property optimization. Main comparisons use 50 candidates per target and
training seeds $\{1,2,42\}$. Candidate count is matched, but compute is not:
cVAE-TC, TC-GEM/FM-TC, and DDPM-TC require 1, 200, and 1,000 neural function
evaluations per candidate, respectively.

\section{Property Models and Target Processing}

\subsection{Forward Property Model}
We use a fixed forward property model to predict density, dielectric constant,
viscosity, diffusion coefficient, and conductivity for an electrolyte
formulation under the queried operating condition. The model is trained
on 9,948 MD records from SL-EDB~\citep{huang2026differentiable}, independently
of the synthetic generator-training corpus. Records are split 70/20/10 into
training, validation, and test sets by solvent--salt system. The predictor's
data cover $-65$--$80~{}^{\circ}\mathrm{C}$ and
$0.1$--$2.0~\mathrm{mol\,kg_{solvent}^{-1}}$, encompassing the generator's
T/C domain. Its parameters are frozen before corpus labeling and candidate
evaluation. Thus, T/C-OOD denotes extrapolation beyond the generator-training
core within the forward predictor's covered T/C range.
Table~\ref{app:tab:forward-evaluator} reports its performance on the held-out test
split. It achieves consistently high accuracy across all five properties, with
a mean $R^2$ of 0.9923 and a mean MAPE of 3.12\%.

\begin{table}[t]
\centering
\begin{tabular}{lrr}
\toprule
Property & $R^2$ & MAPE (\%) \\
\midrule
Density & 0.9983 & 0.24 \\
Dielectric constant & 0.9882 & 3.50 \\
Viscosity & 0.9843 & 5.46 \\
Diffusion coefficient & 0.9950 & 3.23 \\
Conductivity & 0.9959 & 3.16 \\
\midrule
Mean & 0.9923 & 3.12 \\
\bottomrule
\end{tabular}
\caption{This table reports the held-out performance of the fixed forward
property model. Higher $R^2$ and lower MAPE indicate better predictive
performance.}
\label{app:tab:forward-evaluator}
\end{table}

The same frozen model and property transformations are used to label the
constructed corpus and evaluate candidates from every generation method. No
evaluator gradient is used during generation. All inverse-design errors are
computed after applying the fixed property transformations and
training-derived normalization, so the aggregate normalized MAE weights the
five properties equally.

\subsection{Endpoint Property Surrogate}
The endpoint surrogate concatenates the frozen 128-dimensional composition
latent with normalized temperature and molality, projects to width 384, and uses
four residual MLP blocks with expansion factor two and dropout 0.05. It has
2,419,973 parameters and is optimized with Smooth L1 loss ($\beta=0.5$). For
Dense-ID it uses a 63,000/7,000 split of the full corpus. For T/C-OOD it uses
only the 29,737 center-region records, split into 26,763 training and 2,974
validation records, with center-training normalization. Mean normalized
validation MAE is 0.0403 for Dense-ID and 0.0555 for T/C-OOD; the corresponding
mean $R^2$ values are 0.9963 and 0.9937. The center-only surrogate is used in all
reported T/C-OOD results.

\section{Data Construction and Benchmark Splits}

\subsection{Corpus Construction and Composition Counts}
The corpus contains 70,000 formulation--condition records over one to six
solvents, one of nine lithium salts, $T\in[-40,80]~{}^{\circ}\mathrm C$, and
$C\in[0.10,1.00]~\mathrm{mol\,kg_{solvent}^{-1}}$. The sampling recipe combines
594 enumerated-unary, 19,305 enumerated-binary, 12,000 stratified
three- to six-solvent, 11,501 random-fill, 4,200 real-anchor, 8,400 temperature
sweep, 8,400 molality sweep, and 5,600 coupled-extreme records. No MD value
enters generator training or the benchmark metrics. Table~\ref{app:tab:corpus-counts}
reports the resulting record distribution by solvent count.

\begin{table}[!t]
\centering
\small
\begin{tabular}{lrr}
\toprule
Number of solvents & Full corpus & Center view \\
\midrule
1 & 4,542 & 1,643 \\
2 & 34,286 & 14,785 \\
3 & 9,766 & 4,009 \\
4 & 7,820 & 3,380 \\
5 & 6,694 & 2,933 \\
6 & 6,892 & 2,987 \\
\midrule
Total & 70,000 & 29,737 \\
\bottomrule
\end{tabular}
\caption{This table reports record counts by solvent count in the full corpus and the T/C-OOD
center-training view.}
\label{app:tab:corpus-counts}
\end{table}

Canonicalization lowercases names, replaces underscores with spaces, collapses
whitespace, renormalizes component ratios within their groups, and rounds ratios,
temperature, and molality to 4, 4, and 6 decimal places. The full corpus contains
52,654 unique canonical formulations and 70,000 unique formulation--condition
pairs. The minimum solvent fraction after normalization and rounding is 0.0194;
this is the canonicalized counterpart of the sampler's nominal 0.02 lower bound.

\subsection{Dense-ID and T/C-OOD}
Dense-ID trains on the full 70,000-record corpus and evaluates 120 separately
retained targets in the sampled operating domain. T/C-OOD trains only on the
29,737 records in the central region
$T\in[-10,50]~{}^{\circ}\mathrm C$ and
$C\in[0.25,0.85]~\mathrm{mol\,kg_{solvent}^{-1}}$. Its 120 targets comprise 30
low-temperature, 30 high-temperature, 30 low-molality, and 30 high-molality
queries; the untested axis remains within the training core.

\subsection{Regional Temperature--Molality Grid}
The regional analysis uses a $7\times5$ grid spanning the full operating domain.
Each cell contains 30 retained targets, giving 1,050 targets. The temperature
bins are $[-40,-25)$, $[-25,-10)$, $[-10,10)$, $[10,30)$, $[30,50]$,
$(50,65]$, and $(65,80]~{}^{\circ}\mathrm C$; the molality bins are
$[0.10,0.25)$, $[0.25,0.45)$, $[0.45,0.65)$, $[0.65,0.85]$, and
$(0.85,1.00]~\mathrm{mol\,kg_{solvent}^{-1}}$. The middle $3\times3$ block is
the center training region, single-axis departures are edges, and two-axis
departures are corners.

\subsection{Target Leakage Audit}
The primary leakage gate tests source record identity and the canonical
formulation--condition key against the relevant generator-training view. Both
overlap counts are zero for all three target sets. Composition-only overlap is
reported separately because reuse of a formulation at a different operating
condition is allowed by the task definition. Table~\ref{app:tab:leakage-audit}
reports both overlap checks for each target set.

\begin{table}[!t]
\centering
\small
\setlength{\tabcolsep}{4.5pt}
\begin{tabular}{lrrr}
\toprule
Target set & $N$ & Exact pair & Formula only \\
\midrule
Dense-ID & 120 & 0 & 6 (5.0\%) \\
T/C-OOD & 120 & 0 & 39 (32.5\%) \\
Regional T/C & 1,050 & 0 & 31 (3.0\%) \\
\bottomrule
\end{tabular}
\caption{This table reports overlap with the relevant generator-training
partition. ``Exact pair'' requires the canonical formulation and operating
condition; ``Formula only'' ignores operating condition.}
\label{app:tab:leakage-audit}
\end{table}

\subsection{Evaluation Metrics}
For target $i$ and candidate $n$, define
\begin{equation}
e_{i,n}=\frac{1}{5}\sum_{j=1}^{5}
\left|\widehat y_{i,n,j}^{\mathrm{norm}}-y_{i,j}^{\star,\mathrm{norm}}\right|.
\end{equation}
Best@50 is the minimum candidate error per target; Top-10@50 is the mean of the
ten lowest errors; Mean@50 averages all 50. Each is then averaged over targets.
Main results report the mean and sample standard deviation across three training
seeds. Paired appendix intervals first average each target across training
seeds and then bootstrap targets with 20,000 resamples.

\section{Implementation Details}
All methods use a fixed 90/10 train--validation split with split seed 42 and
training seeds $\{1,2,42\}$. Optimization uses Adam with initial learning rate
$10^{-4}$, gradient clipping at 1.0, validation-based learning-rate reduction by
0.5, and early-stopping patience 80. TC-GEM, FM-TC, and DDPM-TC train for at
most 1,000 epochs; cVAE-TC trains for at most 400. TC-GEM, FM-TC, and cVAE-TC
use global batch size 256, while DDPM-TC uses global batch size 1,024. Flow
models use EMA decay 0.999. Training used eight NVIDIA A100 GPUs. At inference,
generation seed 0 is used unless explicitly stated.

Recorded full-benchmark generation times for 120 targets and 50 candidates are
322--466 s for TC-GEM, 593--612 s for FM-TC, 1,905--2,214 s for DDPM-TC, and
184--434 s for cVAE-TC on Dense-ID; corresponding T/C-OOD times are 212--219,
216--382, 1,857--1,984, and 147--173 s. These are measured wall times, not a
hardware-normalized latency benchmark. Table~\ref{app:tab:software} records the
software environment used for the reported experiments.

\begin{table}[!t]
\centering
\small
\begin{tabular}{ll@{\qquad}ll}
\toprule
Package & Version & Package & Version \\
\midrule
Python & 3.11.15 & PyTorch & 2.1.0 \\
NumPy & 1.26.4 & pandas & 2.2.1 \\
SciPy & 1.16.3 & PyYAML & 6.0.1 \\
Matplotlib & 3.10.8 & RDKit & 2023.9.6 \\
\bottomrule
\end{tabular}
\caption{This table lists the software environment used for the reported experiments.}
\label{app:tab:software}
\end{table}

\begin{figure*}[!t]
  \centering
  \includegraphics[width=0.94\textwidth]{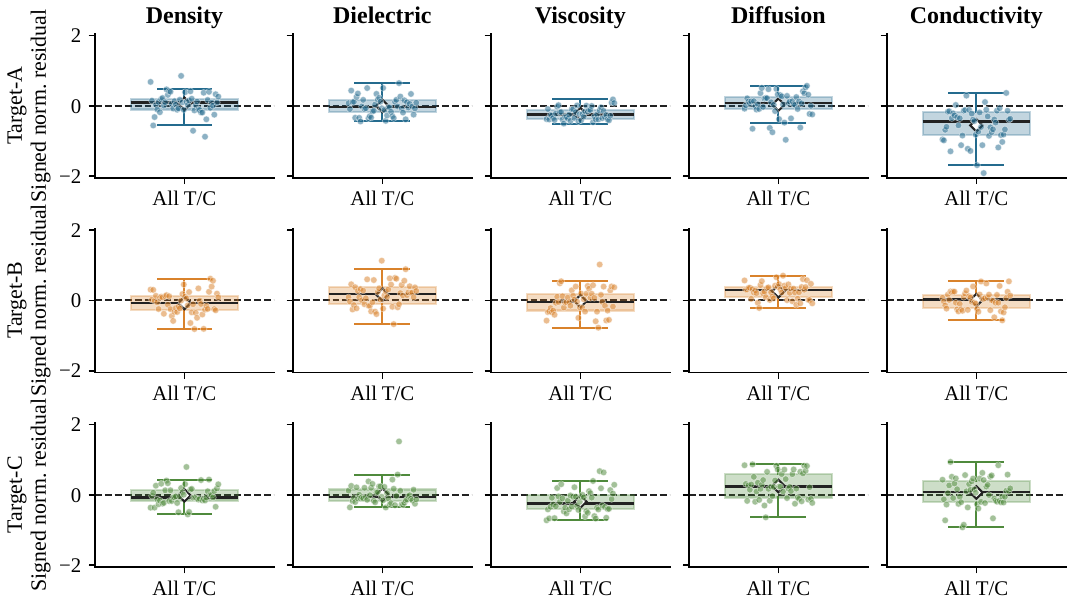}
  \caption{This figure shows the molecular-dynamics residual distributions for TC-GEM, arranged by
  target in rows and property in columns. Each cell contains 52 primary outcomes;
  boxes show the interquartile range, zero denotes exact agreement, and white
  diamonds and black lines mark the means and medians, respectively.}
  \label{app:fig:md-five-property}
\end{figure*}

\begin{figure*}[!t]
  \centering
  \includegraphics[width=0.96\textwidth]{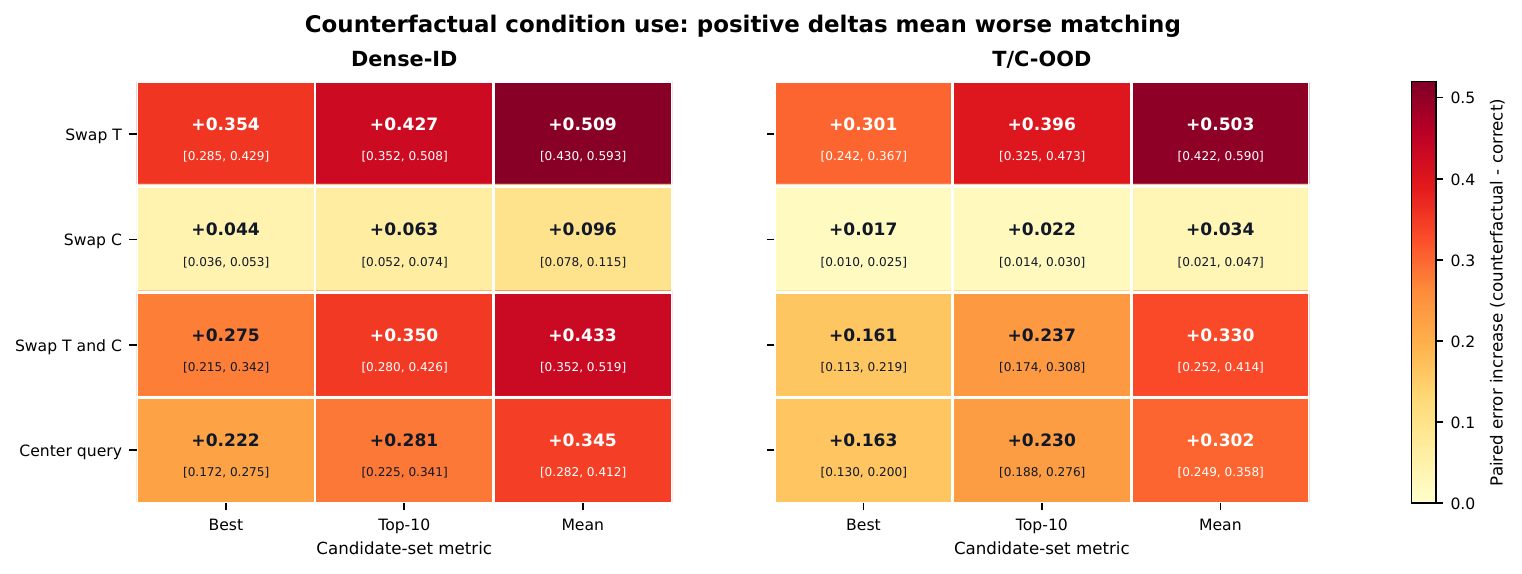}
  \caption{This figure shows the paired error increases after replacing the
  generation condition. Brackets give target-bootstrap 95\% intervals. Each
  benchmark contains 120 targets, three training seeds, and 50 candidates per
  target. All 24 intervals exclude zero, and larger positive values indicate
  greater reliance on the replaced condition.}
  \label{app:fig:h1-counterfactual}
\end{figure*}

\begin{table*}[!t]
\centering
\small
\setlength{\tabcolsep}{4.2pt}
\begin{tabular}{llccc}
\toprule
Benchmark & Generation query & Best $\Delta$ [95\% CI] & Top-10 $\Delta$ [95\% CI] & Mean $\Delta$ [95\% CI] \\
\midrule
\multirow{4}{*}{Dense-ID}
 & Swap $T$ & 0.354 [0.285, 0.429] & 0.427 [0.352, 0.508] & 0.509 [0.430, 0.593] \\
 & Swap $C$ & 0.044 [0.036, 0.053] & 0.063 [0.052, 0.074] & 0.096 [0.078, 0.115] \\
 & Swap $T,C$ & 0.275 [0.215, 0.342] & 0.350 [0.280, 0.426] & 0.433 [0.352, 0.519] \\
 & Center & 0.222 [0.172, 0.275] & 0.281 [0.225, 0.341] & 0.345 [0.282, 0.412] \\
\midrule
\multirow{4}{*}{T/C-OOD}
 & Swap $T$ & 0.301 [0.242, 0.367] & 0.396 [0.325, 0.473] & 0.503 [0.422, 0.590] \\
 & Swap $C$ & 0.017 [0.010, 0.025] & 0.022 [0.014, 0.030] & 0.034 [0.021, 0.047] \\
 & Swap $T,C$ & 0.161 [0.113, 0.219] & 0.237 [0.174, 0.308] & 0.330 [0.252, 0.414] \\
 & Center & 0.163 [0.130, 0.200] & 0.230 [0.188, 0.276] & 0.302 [0.249, 0.358] \\
\bottomrule
\end{tabular}
\caption{This table reports all paired deltas in the counterfactual test.
Intervals bootstrap targets after averaging the three training seeds. Positive
deltas mean that the counterfactual query worsens matching at the original
condition.}
\label{app:tab:h1-counterfactual}
\end{table*}

\begin{figure*}[!t]
  \centering
  \includegraphics[width=0.92\textwidth]{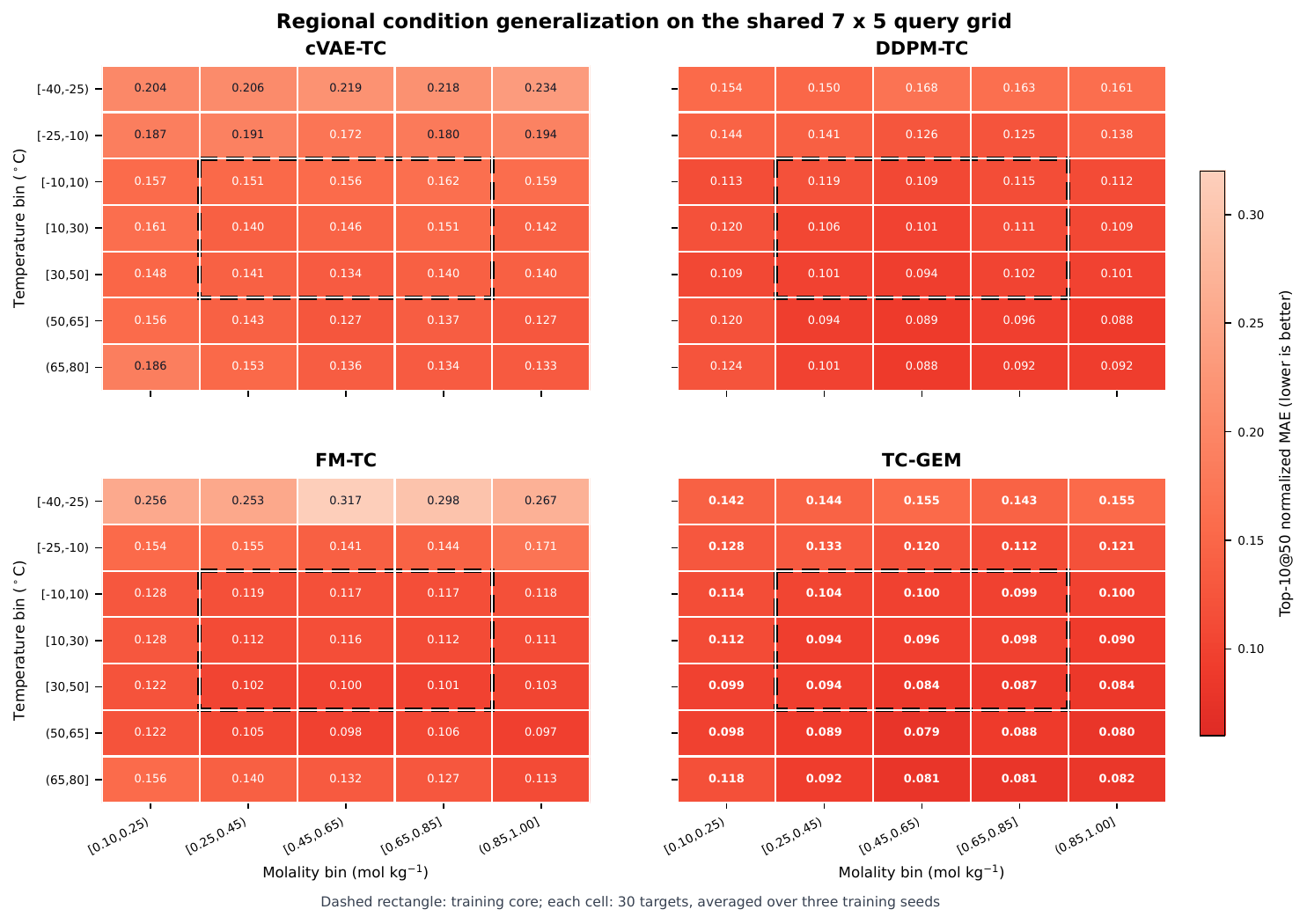}
  \caption{This figure maps Top-10@50 normalized MAE on the shared $7\times5$
  regional grid. Every cell contains 30 targets and is averaged over three
  training seeds. The dashed rectangle marks the center training region; all
  panels use one scale, with darker red indicating lower error as in the
  main-text heatmap.}
  \label{app:fig:h2-regional-top10}
\end{figure*}

\section{Molecular-Dynamics Validation Details}

\subsection{Simulation Protocol and Evaluation Scope}
To provide simulation-space validation independent of the frozen property
evaluator, we evaluate TC-GEM formulations and comparison methods using all-atom
molecular dynamics (MD). The property-distribution analysis evaluates four
TC-GEM candidates for each of three fixed property targets at 13
temperature--molality queries, giving 156 simulations. The Dense-ID and T/C-OOD
method comparison is described in Section~\ref{app:sec:md-method-comparison}.

The 156-formulation analysis used GPU-accelerated GROMACS. The optimized
electrolyte force-field parameters and associated property-analysis procedures
follow \citet{huang2026differentiable}. A cutoff distance of
1.5~nm was used for short-range electrostatic and van der Waals interactions,
while long-range electrostatic interactions were treated using the particle
mesh Ewald method. Bond lengths were constrained using the LINCS algorithm, and
the equations of motion were integrated with a time step of 2~fs. Temperature
was controlled using the Nos\'e--Hoover thermostat, while pressure during the
NPT stages was controlled using the Parrinello--Rahman barostat.

For each formulation, an initial 1-ns NPT simulation was conducted at
$T+100~\mathrm{K}$ under elevated pressure, where $T$ denotes the queried
temperature. This was followed by a 20-ns annealing and equilibration stage
under atmospheric pressure. A 40-ns production simulation was subsequently
performed in the NVT ensemble at the queried temperature $T$. Dielectric
analysis uses the 0--40~ns production trajectory; diffusion, conductivity, and
viscosity analyses use approximately 5--40~ns, with separate fitting or
integration windows for the corresponding estimators.

Density was calculated from the equilibrated system mass and volume. The
dielectric constant was obtained from fluctuations of the total dipole moment,
while viscosity was estimated from the Green--Kubo integral of the
pressure-tensor autocorrelation function. The diffusion coefficient was
calculated from the long-time slope of the mean-squared displacement using the
Einstein relation. Ionic conductivity was evaluated from collective ion
transport correlations using the Onsager formulation. The five MD-derived
properties were normalized using the same property scaling as in the main
evaluation before calculating their deviations from the queried targets.

\paragraph{Integer molecule counts.}
Continuous salt molality is implemented through integer solvent and salt-unit
counts. For solvent molecule counts $N_i$, molar masses $M_i$ in
$\mathrm{g\,mol^{-1}}$, and salt-unit count $N_{\mathrm{salt}}$, the realized
molality is
\begin{equation}
m_{\mathrm{actual}}=\frac{1000N_{\mathrm{salt}}}{\sum_i N_iM_i}
\quad (\mathrm{mol\,kg_{solvent}^{-1}}).
\end{equation}
Solvent volume ratios supplied to system construction are converted to mass
fractions. Counts are rounded and rescaled toward approximately 4,050 atoms
while maintaining charge neutrality, after which molality is recalculated.
The mean, median, and maximum relative deviations from requested molality are
1.834\%, 1.436\%, and 6.981\%, respectively.

\subsection{Five-Property MD Target Distributions}
Figure~\ref{app:fig:md-five-property} summarizes the residual distributions for all
five simulated properties and the three fixed targets.
Across the three targets, normalized MAE is 0.232 for density, 0.238 for
dielectric constant, 0.280 for viscosity, 0.302 for diffusion coefficient, and
0.372 for conductivity; the overall five-property normalized MAE is 0.285.
These residuals combine inverse matching error in evaluator space with the
evaluator-to-MD domain gap and therefore do not isolate generator error.

\subsection{Six-Method MD Comparison}
\label{app:sec:md-method-comparison}
Table~\ref{app:tab:md-six-methods} reproduces main-paper Table~3, comparing TC-GEM
with FM-TC, DDPM-TC, CVAE-TC, cross-condition reuse, and training-library
retrieval on Dense-ID and T/C-OOD. Each generative method contributes the
frozen-predictor-selected Top-1 formulation from 100 proposals per query.
The five MD properties use the same normalization as the main evaluation.
TC-GEM achieves mean normalized errors of 0.1747 and 0.2120 on Dense-ID and
T/C-OOD, respectively, lower than all five comparison methods in both settings.

\begin{table*}[t]
    \centering
    \small
    \setlength{\tabcolsep}{4pt}
    \begin{tabular*}{\textwidth}{@{\extracolsep{\fill}}lrrrrrr@{}}
    \toprule
    Benchmark & TC-GEM & FM-TC & DDPM-TC & CVAE-TC & Center reuse & Library retrieval \\
    \midrule
    Dense-ID & \textbf{0.1747} & 0.2003 & 0.2351 & 0.2533 & 0.5214 & 0.3209 \\
    T/C-OOD & \textbf{0.2120} & 0.3047 & 0.3070 & 0.2402 & 0.6950 & 0.3205 \\
    \bottomrule
    \end{tabular*}\par
    \caption{Five-property MD nMAE for TC-GEM and comparison methods on
    Dense-ID and T/C-OOD. Lower is better.}
    \label{app:tab:md-six-methods}
\end{table*}

\section{Additional Experiments}

\subsection{Counterfactual Use of Temperature and Molality Queries}
The main benchmarks show that TC-GEM can match property targets across queried
operating conditions, but they do not by themselves establish that generation
actually uses the supplied temperature and molality. This experiment tests that
dependence by changing only the generation query and measuring the resulting
loss of accuracy at the original condition.

For each benchmark, the 120 targets are sorted by target identifier and assigned
a fixed seeded nonzero cyclic shift. This produces a bijective derangement, so
every target receives exactly one donor and no target donates to itself. For the
temperature swap, generation uses the donor's temperature and the original
molality; for the molality swap, it uses the original temperature and the
donor's molality; for the joint swap, both values come from the same donor. The
center control uses $20~{}^\circ\mathrm C$ and
$0.55~\mathrm{mol\,kg_{solvent}^{-1}}$. The five target properties are never
changed.

Generation is paired by target, training seed, candidate index, base noise,
generation seed, solver, and NFE. Crucially, every counterfactual candidate is
scored by the frozen evaluator at the original $(T_i,C_i)$. Thus
$\Delta=e_{\mathrm{counterfactual}}-e_{\mathrm{correct}}$ directly measures the
loss in original-query matching caused by supplying an incorrect generation
condition. Figure~\ref{app:fig:h1-counterfactual} visualizes the paired effects, and
Table~\ref{app:tab:h1-counterfactual} reports their exact values and confidence
intervals.

All 24 intervals are positive, confirming that TC-GEM uses the operating query
rather than generating only from the five target properties.

\subsection{Four-Model Regional T/C-OOD Analysis}
The four held-out panels in the main benchmark summarize performance at selected
temperature or molality extremes. This experiment asks whether the comparative
advantage persists across the complete two-dimensional operating domain and
whether it remains visible in the training core, single-axis edges, and
two-axis corners.

All four methods are evaluated on the same 1,050 targets with 30 targets per
grid cell, $N=50$, generation seed 0, training seeds $\{1,2,42\}$, and the
frozen evaluator. TC-GEM uses the center-only endpoint surrogate.
Table~\ref{app:tab:h2-regional-overall} reports the aggregate results, and
Figure~\ref{app:fig:h2-regional-top10} shows their spatial Top-10@50 distribution.

\begin{table}[!t]
\centering
\small
\setlength{\tabcolsep}{3.0pt}
\begin{tabular}{lccc}
\toprule
Method & Best@50 & Top-10@50 & Mean@50 \\
\midrule
cVAE-TC & \shortstack{0.0889\\$\pm0.0016$} & \shortstack{0.1619\\$\pm0.0007$} & \shortstack{0.3998\\$\pm0.0072$} \\
DDPM-TC & \shortstack{0.0655\\$\pm0.0085$} & \shortstack{0.1164\\$\pm0.0166$} & \shortstack{0.3007\\$\pm0.0634$} \\
FM-TC & \shortstack{0.0820\\$\pm0.0066$} & \shortstack{0.1445\\$\pm0.0122$} & \shortstack{0.3352\\$\pm0.0319$} \\
TC-GEM & \shortstack{\textbf{0.0611}\\$\mathbf{\pm0.0029}$} & \shortstack{\textbf{0.1056}\\$\mathbf{\pm0.0052}$} & \shortstack{\textbf{0.2488}\\$\mathbf{\pm0.0104}$} \\
\bottomrule
\end{tabular}
\caption{This table compares the four models on the complete regional grid. Values are mean
$\pm$ sample standard deviation over three training seeds; all 630,000 generated
candidates are structurally valid. Lower is better.}
\label{app:tab:h2-regional-overall}
\end{table}

TC-GEM records Top-10 errors of 0.0952 in the core, 0.1064 at the edges, and
0.1154 at the corners. DDPM-TC is next best, with respective errors of 0.1064,
0.1164, and 0.1276. The edge and corner errors increase more sharply for FM-TC
(0.1515 and 0.1670) and cVAE-TC (0.1624 and 0.1777). For every baseline, paired
target-bootstrap intervals for Best, Top-10, and Mean favor TC-GEM over the full
grid and separately in the core, edges, and corners (36 aggregate comparisons).
Thus, TC-GEM retains the strongest aggregate performance throughout the grid.

\subsection{Training-Library Retrieval Control}
This control asks whether conditional generation adds value beyond returning
existing formulations from the training corpus. It compares TC-GEM with a
simple library search under the same returned candidate count while keeping the
unequal compute requirement explicit.

For each target, the retrieval control selects 50 candidates from the relevant
generator-training partition and re-evaluates them at the exact query $(T,C)$.
Dense-ID retrieves from the full training view; T/C-OOD retrieves only from the
center training view. This matches returned candidate count, not search or
inference compute, so retrieval is a diagnostic control rather than a fifth
generative baseline. This evaluator-space control differs from the MD
comparison in Section~\ref{app:sec:md-method-comparison}.
Table~\ref{app:tab:retrieval-control}
summarizes this candidate-count-matched comparison.

\begin{table}[!t]
\centering
\small
\setlength{\tabcolsep}{2.0pt}
\begin{tabular}{llccc}
\toprule
Benchmark & Method & Best@50 & Top-10@50 & Mean@50 \\
\midrule
Dense-ID & TC-GEM & 0.0438 & 0.0735 & 0.1715 \\
 & Library & 0.0735 & 0.1274 & 0.2448 \\
T/C-OOD & TC-GEM & 0.0550 & 0.1035 & 0.2443 \\
 & Library & 0.1319 & 0.2451 & 0.4849 \\
\bottomrule
\end{tabular}
\caption{This table compares TC-GEM with candidate-count-matched training-library retrieval. TC-GEM is
averaged over three training seeds; retrieval is one deterministic 50-candidate
set per target and is denoted by Library. Compute is unequal and lower error is
better.}
\label{app:tab:retrieval-control}
\end{table}

TC-GEM has lower Best@50, Top-10@50, and Mean@50 error than library retrieval on
both benchmarks. The gap is especially large for Dense-ID and remains clear for
T/C-OOD, showing that the generated candidate pools improve on direct reuse of
training formulations under the frozen evaluator. This is a candidate-quality
control rather than an equal-compute comparison.

\begin{table*}[!t]
\centering
\small
\setlength{\tabcolsep}{4pt}
\begin{tabular*}{\textwidth}{@{\extracolsep{\fill}}cccccc@{}}
\toprule
Benchmark & Method & Best@50 & Top-10@50 & Mean@50 & Valid (\%) \\
\midrule
\multirow[c]{3}{*}{Dense-ID} & TC-GEM & $0.0438 \pm 0.0005$ & $0.0735 \pm 0.0005$ & $0.1715 \pm 0.0016$ & $100.00 \pm 0.00$ \\
 & BAMBOO-MIXER & $0.0575 \pm 0.0018$ & $0.1075 \pm 0.0030$ & $0.2007 \pm 0.0019$ & $67.17 \pm 1.70$ \\
 & ElectrolyteGPT & $0.0455 \pm 0.0006$ & $0.0772 \pm 0.0002$ & $0.1803 \pm 0.0022$ & $94.66 \pm 0.77$ \\
\midrule
\multirow[c]{3}{*}{T/C-OOD} & TC-GEM & $0.0550 \pm 0.0041$ & $0.1035 \pm 0.0065$ & $0.2443 \pm 0.0117$ & $100.00 \pm 0.00$ \\
 & BAMBOO-MIXER & $0.0610 \pm 0.0009$ & $0.1056 \pm 0.0016$ & $0.2443 \pm 0.0095$ & $91.53 \pm 0.95$ \\
 & ElectrolyteGPT & $0.0672 \pm 0.0007$ & $0.1311 \pm 0.0023$ & $0.3137 \pm 0.0097$ & $94.44 \pm 0.89$ \\
\bottomrule
\end{tabular*}
\caption{Electrolyte-generator adaptations on the shared continuous T/C task. Values are mean $\pm$ sample standard deviation over three generator-training seeds. Errors use valid candidates; invalid proposals consume the 50-proposal budget and are not replaced.}
\label{app:tab:domain-generators}
\end{table*}

\subsection{Effect of Candidate Budget}
The main comparisons fix the candidate budget at $N=50$. This experiment tests
whether the method ordering depends on that choice and separates improvements
in the selectable tail from changes in average proposal quality.

\begin{figure}[!t]
  \centering
  \includegraphics[width=0.88\columnwidth]{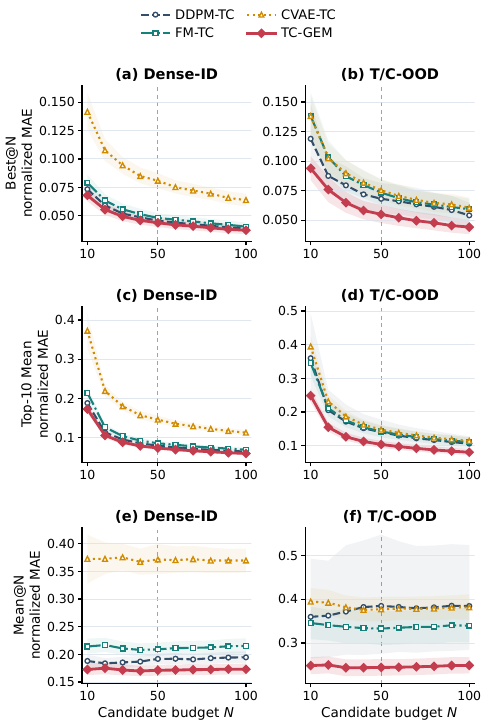}
  \caption{This figure shows how candidate budget affects Best@N, Top-10 mean,
  and Mean@N for Dense-ID and T/C-OOD. The dashed line marks $N=50$, shaded bands show
  target-bootstrap 95\% intervals, and lower values are better. Candidate count
  is not an equal-compute comparison because sampler costs differ.}
  \label{app:fig:candidate-budget}
\end{figure}

Figure~\ref{app:fig:candidate-budget} reports the nested-prefix candidate-budget
results from $N=10$ to $N=100$.
TC-GEM has the lowest aggregate Best@N, Top-10 mean, and Mean@N among the four
methods at every evaluated budget from 10 to 100 on both benchmarks. At
$N=100$, its Dense-ID Best/Top-10/Mean errors are
0.0371/0.0595/0.1733 and its T/C-OOD errors are 0.0442/0.0803/0.2489.
Relative to the strongest baseline for each metric at $N=100$, the reductions
are 4.28\%, 7.55\%, and 11.01\% on Dense-ID and 18.34\%, 24.11\%, and 26.66\%
on T/C-OOD. Mean@N changes by less than 0.6\% between $N=10$ and $N=100$ for
TC-GEM on either benchmark, so the curves measure access to a better selectable
tail rather than a change in the proposal distribution. Overall, TC-GEM remains
the best-performing method throughout the evaluated $N=10$--100 range, with a
larger advantage under T/C-OOD; its lead is therefore not specific to the
main-paper choice of $N=50$.

\begin{table*}[!t]
\centering
\small
\setlength{\tabcolsep}{4pt}
\begin{tabular*}{\textwidth}{@{\extracolsep{\fill}}ccccc@{}}
\toprule
Benchmark & Method & Best@50 & Top-10@50 & Mean@50 \\
\midrule
\multirow[c]{4}{*}{Dense-ID} & TC-GEM & $0.0438 \pm 0.0005$ & $0.0735 \pm 0.0005$ & $0.1715 \pm 0.0016$ \\
 & Library-kNN & 0.0735 & 0.1274 & 0.2448 \\
 & Random-legal & $0.2504 \pm 0.0082$ & $0.4883 \pm 0.0016$ & $1.1449 \pm 0.0086$ \\
 & F2Opt-GP--EI & $0.0810 \pm 0.0011$ & $0.1527 \pm 0.0021$ & $0.6336 \pm 0.0115$ \\
\midrule
\multirow[c]{4}{*}{T/C-OOD} & TC-GEM & $0.0550 \pm 0.0041$ & $0.1035 \pm 0.0065$ & $0.2443 \pm 0.0117$ \\
 & Library-kNN & 0.1319 & 0.2451 & 0.4849 \\
 & Random-legal & $0.3470 \pm 0.0235$ & $0.6695 \pm 0.0099$ & $1.4007 \pm 0.0110$ \\
 & F2Opt-GP--EI & $0.1150 \pm 0.0045$ & $0.2231 \pm 0.0024$ & $0.6861 \pm 0.0063$ \\
\bottomrule
\end{tabular*}
\caption{Comparison at 50 property evaluations per query. Mean $\pm$ sample standard deviation uses training seeds for TC-GEM and search seeds for stochastic controls (1, 2, 42); library retrieval is deterministic. Mean@50 includes initialization and all intermediate search proposals.}
\label{app:tab:budget-search}
\end{table*}

\subsection{Adapted Electrolyte Generators}
\label{app:sec:domain-generators}
We adapt BAMBOO-MIXER~\citep{yang2026bamboo} and
ElectrolyteGPT~\citep{kim2026electrolytegpt} to the same five-property targets
and supplied temperature and molality. Each benchmark uses the same training
partition, 120 queries, frozen evaluator, and budget of 50 proposals per query.
Generator-training seeds are 1, 2, and 42, with generation seed 0. Invalid
proposals consume budget and are not replaced; errors are calculated over valid
candidates and validity is reported separately in Table~\ref{app:tab:domain-generators}.

BAMBOO-MIXER retains its native 384-dimensional representation and 1,000-step
cosine DDPM, with its condition interface extended to five properties plus T/C.
Its shared decoder uses random initialization. ElectrolyteGPT is trained for 20 epochs and sampled at temperature
1 without top-$k$ truncation or a syntax mask. The adaptation generates
composition while taking T/C as supplied conditions.

These are task-specific adaptations: the original methods' representations,
decoders, and training procedures differ from the shared latent interface of
the generic baselines. The BAMBOO decoder configuration is a fixed comparison
setting rather than a claim of validation-optimal tuning or full convergence.
TC-GEM has lower mean errors in this comparison.

\begin{table*}[!t]
\centering
\small
\setlength{\tabcolsep}{4pt}
\begin{tabular*}{\textwidth}{@{\extracolsep{\fill}}ccccc@{}}
\toprule
Benchmark & Variant & Best@50 & Top-10@50 & Mean@50 \\
\midrule
\multirow[c]{4}{*}{Dense-ID} & Full & $0.0438 \pm 0.0005$ & $0.0735 \pm 0.0005$ & $0.1715 \pm 0.0016$ \\
 & w/o Cond-ResMLP & $0.0462 \pm 0.0019$ & $0.0818 \pm 0.0030$ & $0.1989 \pm 0.0074$ \\
 & w/o Mixed Timestep Sampling & $0.0437 \pm 0.0006$ & $0.0760 \pm 0.0024$ & $0.1813 \pm 0.0047$ \\
 & w/o Endpoint Loss & $0.0428 \pm 0.0009$ & $0.0737 \pm 0.0015$ & $0.1732 \pm 0.0029$ \\
\midrule
\multirow[c]{4}{*}{T/C-OOD} & Full & $0.0550 \pm 0.0041$ & $0.1035 \pm 0.0065$ & $0.2443 \pm 0.0117$ \\
 & w/o Cond-ResMLP & $0.0699 \pm 0.0023$ & $0.1347 \pm 0.0017$ & $0.3216 \pm 0.0070$ \\
 & w/o Mixed Timestep Sampling & $0.0607 \pm 0.0031$ & $0.1150 \pm 0.0058$ & $0.2726 \pm 0.0137$ \\
 & w/o Endpoint Loss & $0.0557 \pm 0.0021$ & $0.1041 \pm 0.0035$ & $0.2444 \pm 0.0097$ \\
\bottomrule
\end{tabular*}
\caption{Full three-seed version of main-paper Table 2. Values are mean $\pm$ sample standard deviation across training seeds 1, 2, and 42. Lower is better. Endpoint Loss abbreviates Endpoint Property Consistency Loss.}
\label{app:tab:ablation-three-seed}
\end{table*}

\begin{table*}[!t]
\centering
\small
\setlength{\tabcolsep}{4pt}
\begin{tabular*}{\textwidth}{@{\extracolsep{\fill}}ccccc@{}}
\toprule
Benchmark & Variant & Metric & $\Delta$ & Paired 95\% interval \\
\midrule
\multirow[c]{9}{*}{Dense-ID} & w/o Cond-ResMLP & Best@50 & $+0.0025$ & $[-0.0004, +0.0055]$ \\
 & w/o Cond-ResMLP & Top-10@50 & $+0.0083$ & $[+0.0050, +0.0114]$ \\
 & w/o Cond-ResMLP & Mean@50 & $+0.0274$ & $[+0.0203, +0.0344]$ \\
 & w/o Mixed Timestep Sampling & Best@50 & $-0.0001$ & $[-0.0025, +0.0025]$ \\
 & w/o Mixed Timestep Sampling & Top-10@50 & $+0.0025$ & $[+0.0001, +0.0049]$ \\
 & w/o Mixed Timestep Sampling & Mean@50 & $+0.0098$ & $[+0.0058, +0.0137]$ \\
 & w/o Endpoint Loss & Best@50 & $-0.0009$ & $[-0.0034, +0.0014]$ \\
 & w/o Endpoint Loss & Top-10@50 & $+0.0002$ & $[-0.0017, +0.0018]$ \\
 & w/o Endpoint Loss & Mean@50 & $+0.0017$ & $[-0.0014, +0.0043]$ \\
\midrule
\multirow[c]{9}{*}{T/C-OOD} & w/o Cond-ResMLP & Best@50 & $+0.0150$ & $[+0.0071, +0.0226]$ \\
 & w/o Cond-ResMLP & Top-10@50 & $+0.0311$ & $[+0.0208, +0.0413]$ \\
 & w/o Cond-ResMLP & Mean@50 & $+0.0773$ & $[+0.0577, +0.0971]$ \\
 & w/o Mixed Timestep Sampling & Best@50 & $+0.0057$ & $[-0.0007, +0.0132]$ \\
 & w/o Mixed Timestep Sampling & Top-10@50 & $+0.0115$ & $[+0.0017, +0.0220]$ \\
 & w/o Mixed Timestep Sampling & Mean@50 & $+0.0283$ & $[+0.0067, +0.0484]$ \\
 & w/o Endpoint Loss & Best@50 & $+0.0007$ & $[-0.0031, +0.0046]$ \\
 & w/o Endpoint Loss & Top-10@50 & $+0.0006$ & $[-0.0024, +0.0042]$ \\
 & w/o Endpoint Loss & Mean@50 & $+0.0001$ & $[-0.0061, +0.0050]$ \\
\bottomrule
\end{tabular*}
\caption{Paired ablation differences ($\Delta=$ ablated variant minus Full). Positive values favor Full. Intervals jointly resample matched training seeds and target queries.}
\label{app:tab:ablation-paired}
\end{table*}

\begin{table*}[!t]
\centering
\small
\setlength{\tabcolsep}{4pt}
\begin{tabular*}{\textwidth}{@{\extracolsep{\fill}}ccccc@{}}
\toprule
Benchmark & Method & Best@50 & Top-10@50 & Mean@50 \\
\midrule
\multirow[c]{4}{*}{Dense-ID} & TC-GEM & $0.0222 \pm 0.0015$ & $0.0416 \pm 0.0027$ & $0.1198 \pm 0.0067$ \\
 & FM-TC & $0.0310 \pm 0.0005$ & $0.0614 \pm 0.0013$ & $0.1732 \pm 0.0024$ \\
 & DDPM-TC & $0.0299 \pm 0.0015$ & $0.0569 \pm 0.0030$ & $0.1562 \pm 0.0075$ \\
 & CVAE-TC & $0.0653 \pm 0.0028$ & $0.1266 \pm 0.0013$ & $0.3273 \pm 0.0035$ \\
\midrule
\multirow[c]{4}{*}{T/C-OOD} & TC-GEM & $0.0321 \pm 0.0043$ & $0.0658 \pm 0.0077$ & $0.1781 \pm 0.0242$ \\
 & FM-TC & $0.0515 \pm 0.0028$ & $0.1033 \pm 0.0020$ & $0.2807 \pm 0.0028$ \\
 & DDPM-TC & $0.0419 \pm 0.0014$ & $0.0912 \pm 0.0088$ & $0.2773 \pm 0.0265$ \\
 & CVAE-TC & $0.0541 \pm 0.0043$ & $0.1124 \pm 0.0040$ & $0.3074 \pm 0.0133$ \\
\bottomrule
\end{tabular*}
\caption{Forward-predictor replacement with MolSets. Each method is retrained using MolSets labels and evaluated against MolSets query targets. Values are mean $\pm$ sample standard deviation over three training seeds; Mean@50 uses valid candidates.}
\label{app:tab:molsets-replacement}
\end{table*}

\subsection{Retrieval and Optimization at a Fixed Property Budget}
\label{app:sec:budget-search}
We compare TC-GEM with training-library retrieval, random legal-formulation
sampling, and adapted F2Opt Bayesian optimization~\citep{vogler2024autonomous}
on the same 120 queries per benchmark (Table~\ref{app:tab:budget-search}).
One property evaluation means predicting all five properties for one formulation
at the queried T/C. Every method receives a budget of 50 such evaluations per
query. Retrieval uses the corresponding training partition; random sampling
draws one to six solvents and one salt subject to the formulation constraints.

F2Opt retains the official single-task Gaussian-process/expected-improvement
optimizer and uses 76 composition features (67 solvent fractions and nine salt
indicators). Ten library-selected initial evaluations count toward the budget,
followed by 40 sequential selections. The native candidate sampler is adapted
to the benchmark's sparse solvent mixtures and fixed query molality: each step
ranks 1,000 unevaluated legal candidates by acquisition value, then evaluates
only the selected formulation with the property predictor. This tests the
adapted optimizer on our task, not the original distributed experimental workflow.

TC-GEM has lower aggregate errors than these controls at this budget. Equal
property-evaluation budgets do not imply equal computational cost. TC-GEM uses
100 Heun steps (200 velocity-network evaluations per sample); the final
generator-training runs total 12.31/4.89 GPU-hours for Dense-ID/T/C-OOD across
the three seeds, excluding the shared encoder, decoder, endpoint surrogate,
forward predictor, and corpus-labeling costs. F2Opt additionally fits a GP and
optimizes acquisition values online for each query; these operations consume
compute even when they do not call the property predictor.

\subsection{Three-Seed Ablations}
\label{app:sec:three-seed-ablations}
Table~\ref{app:tab:ablation-three-seed} expands main-paper Table 2 with sample
standard deviations over matched training seeds 1, 2, and 42. All variants use
the same split, generation seed 0, 120 targets per benchmark, 50 proposals per
target, and 100-step Heun solver. The T/C-OOD endpoint surrogate is trained
only on the center-region partition. Table~\ref{app:tab:ablation-paired} gives
paired ablation-minus-Full differences and intervals from joint resampling of
training seeds and target queries.

\begin{table*}[!t]
\centering
\small
\setlength{\tabcolsep}{4pt}
\begin{tabular*}{\textwidth}{@{\extracolsep{\fill}}cccccccc@{}}
\toprule
Benchmark & Method & $F_{.05}$ & $S_{.05}$ & $F_{.10}$ & $S_{.10}$ & $F_{.15}$ & $S_{.15}$ \\
\midrule
\multirow[c]{4}{*}{Dense-ID} & TC-GEM & $1.91 \pm 0.03$ & $1.84 \pm 0.02$ & $12.55 \pm 0.23$ & $12.19 \pm 0.22$ & $24.84 \pm 0.53$ & $24.16 \pm 0.47$ \\
 & FM-TC & $1.29 \pm 0.05$ & $1.27 \pm 0.03$ & $8.65 \pm 0.53$ & $8.46 \pm 0.54$ & $19.39 \pm 0.55$ & $18.99 \pm 0.54$ \\
 & DDPM-TC & $1.48 \pm 0.17$ & $1.41 \pm 0.14$ & $9.85 \pm 0.50$ & $9.57 \pm 0.41$ & $21.31 \pm 0.54$ & $20.73 \pm 0.48$ \\
 & CVAE-TC & $0.31 \pm 0.05$ & $0.30 \pm 0.06$ & $2.43 \pm 0.17$ & $2.34 \pm 0.17$ & $6.98 \pm 0.71$ & $6.71 \pm 0.72$ \\
\midrule
\multirow[c]{4}{*}{T/C-OOD} & TC-GEM & $0.93 \pm 0.12$ & $0.90 \pm 0.10$ & $5.92 \pm 0.79$ & $5.62 \pm 0.67$ & $13.83 \pm 1.01$ & $13.01 \pm 0.74$ \\
 & FM-TC & $0.56 \pm 0.18$ & $0.54 \pm 0.16$ & $3.46 \pm 0.73$ & $3.34 \pm 0.66$ & $8.83 \pm 1.70$ & $8.41 \pm 1.60$ \\
 & DDPM-TC & $0.73 \pm 0.25$ & $0.67 \pm 0.23$ & $4.12 \pm 1.16$ & $3.81 \pm 1.00$ & $10.29 \pm 2.90$ & $9.44 \pm 2.47$ \\
 & CVAE-TC & $0.56 \pm 0.07$ & $0.51 \pm 0.08$ & $3.51 \pm 0.06$ & $3.11 \pm 0.04$ & $8.24 \pm 0.11$ & $7.32 \pm 0.17$ \\
\bottomrule
\end{tabular*}
\caption{Distinct qualifying formulations ($F_\tau$) and solvent-support/salt combinations ($S_\tau$) per query at normalized MAE $\leq\tau$, from the same 50 proposals. Values are mean $\pm$ sample standard deviation over three training seeds; larger counts indicate more distinct choices at the stated quality threshold.}
\label{app:tab:quality-diversity}
\end{table*}

\begin{table*}[!t]
\centering
\small
\setlength{\tabcolsep}{4pt}
\begin{tabular*}{\textwidth}{@{\extracolsep{\fill}}ccccc@{}}
\toprule
Benchmark & Method & Support Jaccard & Composition TV & Salt mismatch \\
\midrule
\multirow[c]{4}{*}{Dense-ID} & TC-GEM & $0.8882 \pm 0.0017$ & $0.8244 \pm 0.0026$ & $0.8375 \pm 0.0039$ \\
 & FM-TC & $0.8868 \pm 0.0014$ & $0.8166 \pm 0.0020$ & $0.8129 \pm 0.0069$ \\
 & DDPM-TC & $0.8871 \pm 0.0033$ & $0.8239 \pm 0.0054$ & $0.8176 \pm 0.0028$ \\
 & CVAE-TC & $0.8790 \pm 0.0022$ & $0.8256 \pm 0.0051$ & $0.8609 \pm 0.0078$ \\
\midrule
\multirow[c]{4}{*}{T/C-OOD} & TC-GEM & $0.8051 \pm 0.0134$ & $0.6594 \pm 0.0212$ & $0.8350 \pm 0.0123$ \\
 & FM-TC & $0.8122 \pm 0.0198$ & $0.6691 \pm 0.0290$ & $0.8301 \pm 0.0141$ \\
 & DDPM-TC & $0.8183 \pm 0.0445$ & $0.7175 \pm 0.0817$ & $0.8248 \pm 0.0149$ \\
 & CVAE-TC & $0.7731 \pm 0.0074$ & $0.6609 \pm 0.0119$ & $0.8514 \pm 0.0085$ \\
\bottomrule
\end{tabular*}
\caption{Within-query diversity across valid candidate pairs, averaged over targets and then training seeds. Entries are mean $\pm$ sample standard deviation. Jaccard distance uses solvent supports; total-variation (TV) distance uses solvent mole fractions. Salt mismatch is the fraction of pairs with different salt identities.}
\label{app:tab:within-query-diversity}
\end{table*}

\subsection{Replacing the Forward Predictor with MolSets}
\label{app:sec:molsets-replacement}
To test sensitivity to the choice of forward predictor, we replace it with a
MolSets-based mixture model~\citep{zhang2024molsets}, adapted to predict the five
properties under the supplied T/C. We retain the original formulation and T/C
anchors, relabel the 70,000 corpus records and 240 queries with MolSets, and
retrain all four generators on their corresponding Dense-ID and center-region
partitions using seeds 1, 2, and 42. MolSets provides both training labels and
query targets, and scores the generated candidates under the original property
normalization. The budget remains 50 proposals per query without replacement of
invalid proposals.

Table~\ref{app:tab:molsets-replacement} reports this replacement experiment.
TC-GEM retains the lowest aggregate Best@50, Top-10@50, and Mean@50 among the
four generators in both settings. Since replacing the predictor also changes
the target values, absolute errors should not be directly compared across
predictors as a measure of improved physical accuracy.

\begin{table*}[!t]
\centering
\small
\setlength{\tabcolsep}{4pt}
\begin{tabular*}{\textwidth}{@{\extracolsep{\fill}}cccccc@{}}
\toprule
Benchmark & Method & Novel support/salt (\%) & Exact repeat (\%) & Nearest Jaccard & Same-support TV \\
\midrule
\multirow[c]{4}{*}{Dense-ID} & TC-GEM & $58.13 \pm 1.33$ & $6.19 \pm 0.11$ & $0.1996 \pm 0.0047$ & $0.2149 \pm 0.0039$ \\
 & FM-TC & $58.97 \pm 0.44$ & $4.91 \pm 0.38$ & $0.2050 \pm 0.0025$ & $0.2253 \pm 0.0049$ \\
 & DDPM-TC & $62.11 \pm 0.31$ & $5.19 \pm 0.25$ & $0.2131 \pm 0.0007$ & $0.2228 \pm 0.0026$ \\
 & CVAE-TC & $60.59 \pm 6.42$ & $1.61 \pm 0.35$ & $0.2068 \pm 0.0315$ & $0.2309 \pm 0.0046$ \\
\midrule
\multirow[c]{4}{*}{T/C-OOD} & TC-GEM & $56.69 \pm 0.35$ & $8.01 \pm 0.79$ & $0.0995 \pm 0.0028$ & $0.2409 \pm 0.0062$ \\
 & FM-TC & $58.43 \pm 1.16$ & $4.67 \pm 1.83$ & $0.0908 \pm 0.0017$ & $0.2590 \pm 0.0162$ \\
 & DDPM-TC & $59.18 \pm 4.14$ & $7.21 \pm 1.18$ & $0.1112 \pm 0.0223$ & $0.2475 \pm 0.0079$ \\
 & CVAE-TC & $62.77 \pm 2.56$ & $3.45 \pm 1.34$ & $0.1067 \pm 0.0172$ & $0.2446 \pm 0.0107$ \\
\bottomrule
\end{tabular*}
\caption{Novelty relative to each generator's actual training partition, over all valid candidates. Values are mean $\pm$ sample standard deviation across three seeds. Exact repeats use normalized composition ratios rounded to four decimals. Same-support TV is conditional on the solvent-support/salt combination occurring in training.}
\label{app:tab:training-novelty}
\end{table*}

\subsection{Quality, Within-Query Diversity, and Training Novelty}
\label{app:sec:quality-diversity-novelty}
We analyze the same frozen 50-proposal pools and three training seeds used in
the main comparison. Formulations are canonicalized by normalizing component
ratios and rounding to four decimals in fixed vocabulary order. A support/salt
combination records solvent identities and salt identity while ignoring ratios.

Table~\ref{app:tab:quality-diversity} counts distinct formulations and support/salt
combinations within each query at normalized-MAE thresholds 0.05, 0.10, and
0.15. TC-GEM provides the largest mean number of distinct qualifying choices
at each threshold on both benchmarks. This jointly measures matching quality
and diversity at the same query, rather than pooling different query conditions.
Table~\ref{app:tab:within-query-diversity} separately reports pairwise solvent-support
Jaccard distance, solvent-composition total variation, and salt mismatch over
valid candidates without a quality threshold.

Table~\ref{app:tab:training-novelty} measures novelty against each generator's
actual training partition. For TC-GEM, 58.13\%/56.69\% of valid candidates have
unseen support/salt combinations on Dense-ID/T/C-OOD, while 6.19\%/8.01\%
exactly repeat canonical training formulations. Nearest-support Jaccard distance
is computed over training solvent supports; same-support composition TV is
defined only when the exact support/salt combination is present in training.
These novelty statistics use all valid candidates and are distinct from the
quality-filtered counts. Novelty is not uniformly highest for TC-GEM: its main
advantage here is providing more distinct candidates that meet the target-error
thresholds.

\FloatBarrier
\putbib[aaai2027]
\end{bibunit}
\end{document}

%% file: tables/md_six_methods.tex
\begin{table*}[t]
    \centering
    \small
    \setlength{\tabcolsep}{4pt}
    \begin{tabular*}{\textwidth}{@{\extracolsep{\fill}}lrrrrrr@{}}
    \toprule
    Benchmark & TC-GEM & FM-TC & DDPM-TC & CVAE-TC & Center reuse & Library retrieval \\
    \midrule
    Dense-ID & \textbf{0.1747} & 0.2003 & 0.2351 & 0.2533 & 0.5214 & 0.3209 \\
    T/C-OOD & \textbf{0.2120} & 0.3047 & 0.3070 & 0.2402 & 0.6950 & 0.3205 \\
    \bottomrule
    \end{tabular*}\par
    \caption{Five-property MD nMAE for TC-GEM and comparison methods on
    Dense-ID and T/C-OOD. Lower is better.}
    \label{tab:md-six-methods}
\end{table*}